\documentclass[letterpaper]{article} 
\usepackage{aaai2027}  
\usepackage[hyphens]{url}  
\usepackage{graphicx} 
\usepackage{natbib}  
\usepackage{caption} 
\usepackage{algorithm}
\usepackage{algorithmic}

\usepackage{enumitem}
\usepackage{multirow}
\usepackage{array}
\usepackage{xcolor}
\usepackage{breqn}  
\usepackage{amsmath} 
\usepackage{amssymb}  
\usepackage{dashrule}

\usepackage{newfloat}
\usepackage{listings}
\DeclareCaptionStyle{ruled}{labelfont=normalfont,labelsep=colon,strut=off} 
\floatstyle{ruled}
\newfloat{listing}{tb}{lst}{}
\floatname{listing}{Listing}

\usepackage{booktabs}

\title{What and How: A Content-Style Dual-View Framework for \\ Machine-Revised Text Detection}
\author{
    Zhe Luo\textsuperscript{\rm 1},
    Di Wu\textsuperscript{\rm 1, \rm 2}\corresponding,
    Xuezheng Liu\textsuperscript{\rm 1},
    Chunyu Guo\textsuperscript{\rm 1},
    Guocong Quan\textsuperscript{\rm 1}
}
\affiliations{
    \textsuperscript{\rm 1}Sun Yat-sen University, Guangzhou, China\\
    \textsuperscript{\rm 2}the Key Laboratory of Machine Intelligence and Advanced Computing (Sun Yat-sen University), Ministry of Education, China\\

    \{luozh97, guochy53\}@mail2.sysu.edu.cn, \{wudi27, liuxzh36, quangc\}@mail.sysu.edu.cn
}

\begin{document}

\maketitle

\begin{abstract}
The widespread adoption of large language models (LLM) has led to a proliferation of machine-revised text—such as polished, expanded, or rewritten text—across diverse domains, posing serious threats to information integrity and credibility. In response, a variety of detection methods have been developed to differentiate between  human-written text (HWT) and machine-revised text (MRT). However, most existing methods predominantly rely on likelihood- or distribution-based statistical features to capture LLM fingerprints, resulting in detectors that are overly sensitive to surface vocabulary preferences and fluency patterns. Consequently, these models often degrade substantially under distribution shifts, particularly when transferred to new domains or tasks. To address this issue, we design a novel \textbf{C}ontent-\textbf{S}tyle \textbf{D}ual-view \textbf{F}ramework (\textbf{CSDF}) that jointly leverages \textbf{Content} (\textit{"what is written"}) and \textbf{Style} (\textit{"how it is written"}), enabling more accurate detection across diverse domains and tasks. The two views are naturally complementary: the content view extracts semantic features from the representation space, while the style view captures generation preferences from the distribution space. Specifically, \textbf{(1)} in the content view, we propose Hierarchical Content Modeling (HCM) and Content Preference Perception (CPP) to capture multi-granularity content features and characterize differences between HWT and MRT; \textbf{(2)} in the style view, we introduce Style Preference Learning (SPL) to capture style patterns from both HWT and MRT, which are then combined with content features to enable robust detection. We conduct experiments across four domains, eight model families, and four types of machine-operated texts. Using only 500 sample pairs and less than 10 minutes of training, CSDF achieves an average absolute improvement of 17.93 percentage points on texts modified by mainstream closed-source models.
\end{abstract}

\begin{links}
    \link{Code}{https://github.com/12sakura/CSDF}
\end{links}

\section{1. Introduction}
\label{sec.1}
Recently, large language models (LLMs) have demonstrated capabilities in text generation and refinement, enabling them to modify text with stylistic fidelity that closely resembles human-authored text. Such capabilities have shown promise across diverse applications, including social media, online reviews, and question-answering systems. However, these strengths facilitate the automated creation of misleading narratives, the fabrication of user experiences, and the manipulation of public opinion, posing a systemic threat to public trust and the integrity of academic discourse. Therefore, developing effective detection methods to address the potential misuse of LLMs has become a particularly critical task for safeguarding information reliability and trustworthiness \cite{fu2025detectanyllm, zhou2025adadetectgpt}.

\begin{figure}[t!]
  \centering
  \includegraphics[width=\linewidth]{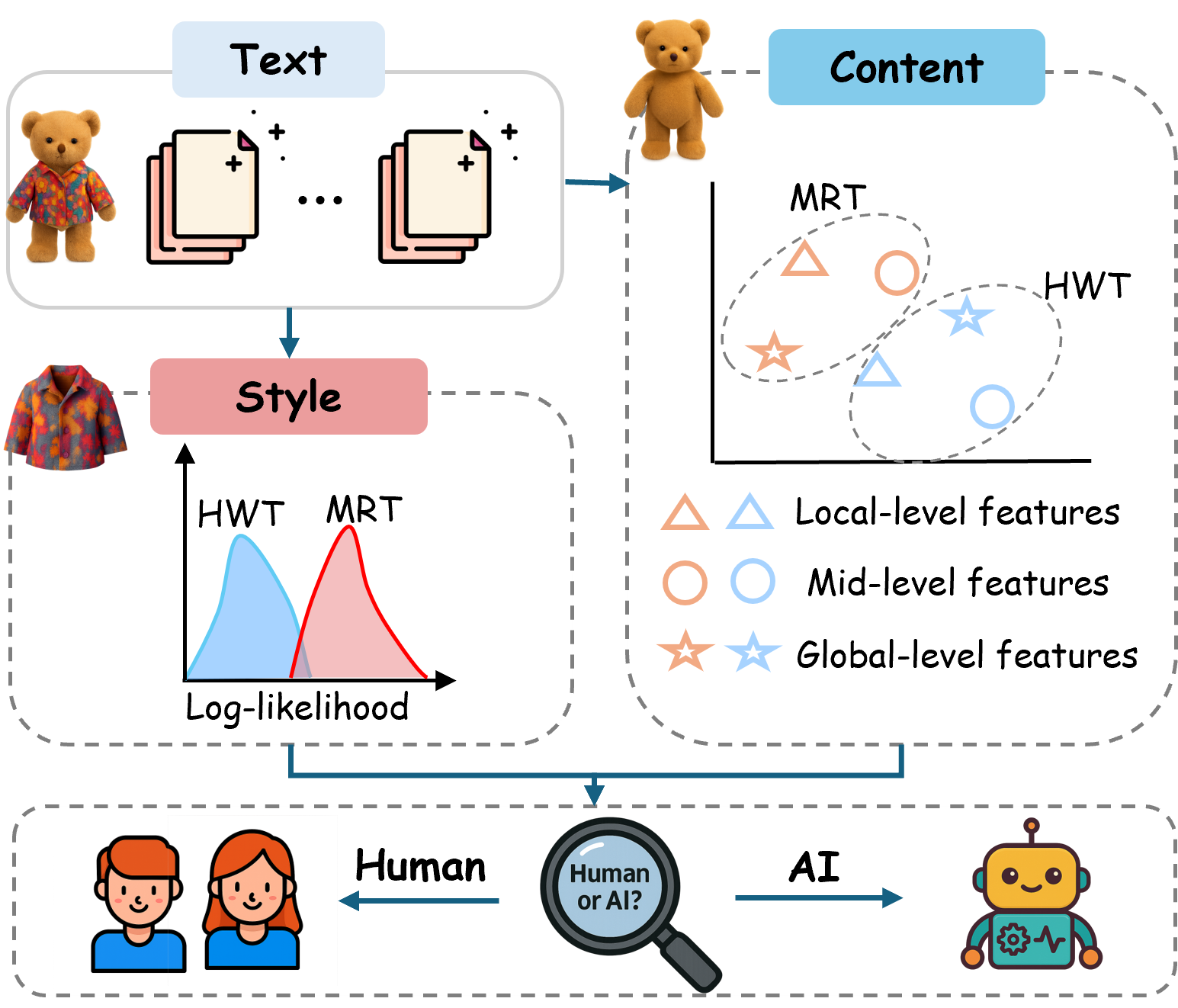}
  \caption{The architecture of CSDF. It models text from two complementary views: content and style. The content view operates in the representation space to capture multi-granularity semantic structure, while the style view operates in the distribution space to capture generation preferences.}
  \label{fig1}
\end{figure}

To address this issue, researchers \cite{bao2025decoupling, hu2023radar} have proposed various detection methods to accurately and reliably distinguish between human-written text (HWT)  and machine-revised text (MRT). These methods primarily focus on mining likelihood- or distribution-based statistical features to extract discriminative cues for separating HWT and MRT \cite{mitchell2023detectgpt, bao2023fast, zhu2025dna}. However, such cues predominantly rely on specific vocabulary preferences or fluency. While these detectors can perform well in-domain or under simple settings, their transferability remains limited, resulting in poor generalization across diverse domains and tasks. This limitation mainly arises because existing detectors rely on a single feature space—either representation-based or distribution-based—which makes them prone to overfitting domain-specific surface cues that fail to transfer effectively in cross-domain and cross-task scenarios.

We revisit machine-revised text detection (MRTD) from a dual-view perspective by jointly leveraging two complementary feature spaces to capture richer and more transferable cues. As illustrated in Figure \ref{fig1}, we interpret a text through two complementary views—\textit{content} ("what is written") and \textit{style} ("how it is written"): (1) \textbf{Content} refers to what is written. We extract content features from the representation space (hidden states) and perform a multi-granularity contextual modeling at local, mid-range, and global levels. In Figure \ref{fig1}, content corresponds to the "bear", which represents the semantic and contextual information of the text; (2) \textbf{Style} denotes how the text is written. We capture style patterns from the distribution space, where the model's token-level generation preferences—reflected in probability distributions—reveal systematic differences between HWT and MRT. In Figure \ref{fig1}, style corresponds to the "shirt", which exhibits greater variability and reflects expressive characteristics. Since the two views operate in different feature spaces, they provide naturally complementary cues for detection.

To this end, we propose a novel content-style dual-view framework (\textbf{CSDF}) for MRTD, which models a text from two complementary views: content and style. In the content view, we develop (1) \textbf{Hierarchical Content Modeling (HCM)} to capture content features at multiple granularities through local, mid-range, and global context scopes, and (2) \textbf{Content Preference Perception (CPP)} built upon HCM to effectively capture shared and unique features across these granularities, thereby enhancing the content representation capability. In the style view, we introduce (3) \textbf{Style Preference Learning (SPL)} to extract style patterns from both HWT and MRT, which are then combined with content features to enhance generalization in cross-domain and cross-task scenarios. We evaluate CSDF across multiple domains and challenging tasks. Experimental results show that CSDF requires only a modest amount of training data and time—just 500 sample pairs and under 10 minutes—to achieve an average AUROC improvement of 17.93 percentage points on texts modified by mainstream closed-source models, while also significantly outperforming the commercial detector GPT-Zero. Our contributions can be summarized as follows:

\begin{itemize}
\item We introduce a content-style dual-view perspective for MRTD. The content view operates in the representation space to capture multi-granularity semantic and contextual features, while the style view operates in the distribution space to capture token-level generation preferences. Their complementarity enables more reliable distinction under domain and task shifts.

\item Based on this perspective, we propose a novel content-style dual-view framework (\textbf{CSDF}), which explicitly models multi-granularity content features and stylistic patterns in two dedicated views and effectively integrates them to deliver stronger generalization in cross-domain scenarios.

\item We conduct extensive experiments on four cross-domain datasets, covering MRT from eight model families and four machine-editing operations. CSDF consistently outperforms ImBD, improving average AUROC by 6.86, 27.93, 32.11, and 30.50 percentage points on challenging cross-domain texts polished by GPT-5.6, Claude-sonnet-5, Gemini-3.5, and Grok-4.5, respectively.
\end{itemize}

\begin{figure*}[t!]
  \centering
  \includegraphics[width=\linewidth]{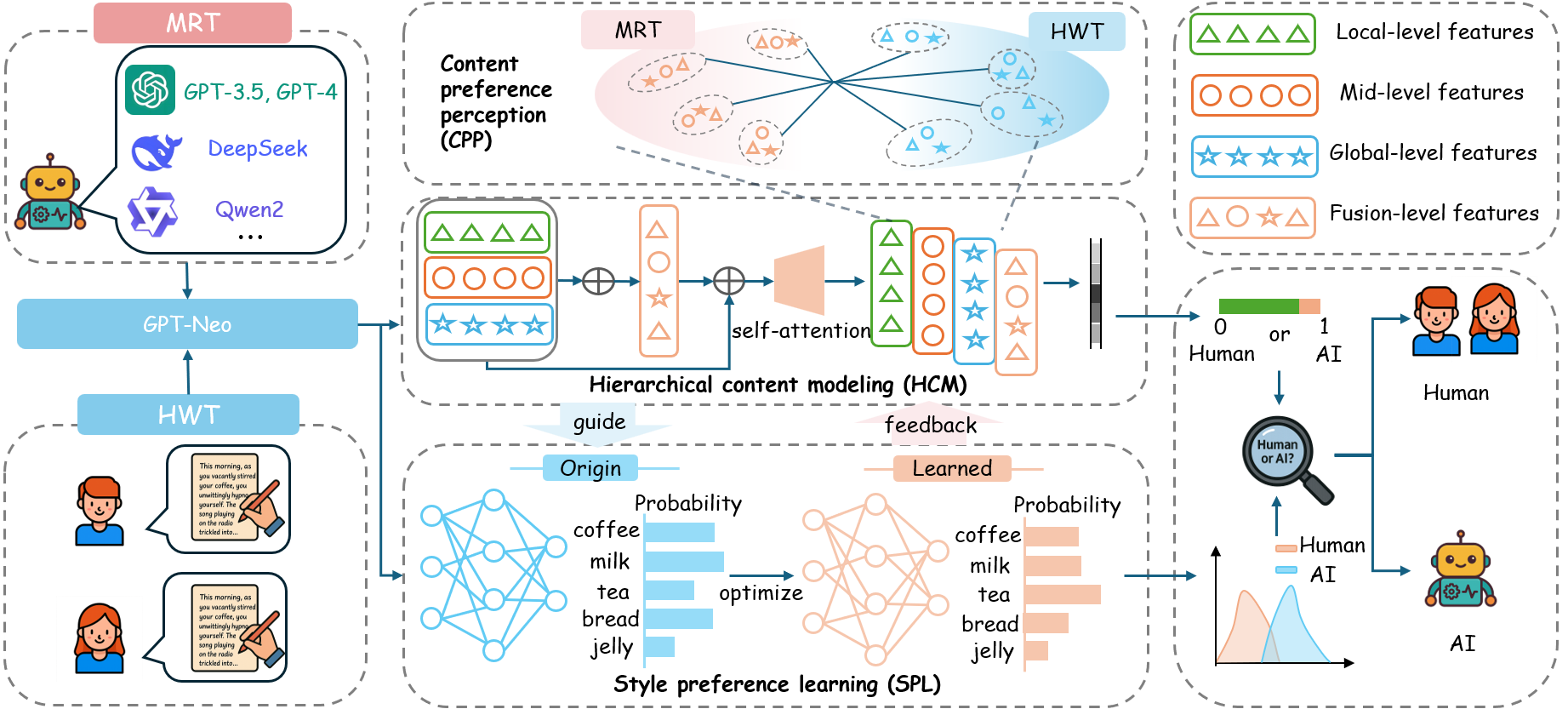}
  \caption{Overview of CSDF. The model is primarily divided into two view-specific branches: content and style. The former consists of Hierarchical Content Modeling (HCM) and Content Preference Perception (CPP), which collaboratively capture multi-granularity content features from hidden states. The latter, implemented through Style Preference Learning (SPL), captures style patterns from logits. The complementarity of the two views further enhances detection performance.}
  \label{fig2}
\end{figure*}

\section{2. Related Work}
Recently, LLMs like the GPT series \cite{radford2019language} and the Llama series \cite{touvron2023llama} have demonstrated an impressive ability to generate or modify texts that are increasingly indistinguishable from humans in terms of fluency and coherence at scale. While this capability has driven innovation across various fields, it has also posed significant challenges, particularly in areas like academic integrity, news authenticity, and information security \cite{jawahar2019does, bommasani2023holistic, dugan2024raid}. Therefore, the development of technologies capable of effectively identifying the source of texts has become crucial. The current machine-revised text detection (MRTD) methods are divided into two paradigms: training-based methods \cite{verma2023ghostbuster, zhou2025kill, li2025prdetect} and metric-based methods \cite{xu2024training, ma2024zero, vasilatos2023howkgpt}. The former typically treats the task as a supervised learning problem, training the model on large-scale datasets to learn the feature differences between HWT and MRT; the latter does not rely on explicit labels, but instead uses statistical metrics (such as perplexity, entropy, linguistic fluency, etc.) to measure the naturalness and stylistic features of the text, thereby determining its generative properties.

\noindent \textbf{Training-based methods} formalize the MRTD problem as a binary classification task. These methods typically leverage pre-trained language models as powerful feature extractors, such as BERT \cite{devlin2019bert} or RoBERTa \cite{liu2019roberta}, and then fine-tune these models on large-scale datasets containing human-written text (HWT) and machine-revised texts (MRT) \cite{solaiman2019release, zellers2019defending, song2025deep} to learn the subtle semantic, syntactic, and stylistic differences between the two. For example, MPU \cite{tian2023multiscale} converts the MRTD problem into a positive-unlabeled problem, achieving significant results in short text detection. DeTeCtive \cite{guo2024detective} enhances the acquisition of diverse writing styles by integrating a robust information retrieval system for the precise identification. DP-Net \cite{zhou2025kill} introduces reinforcement learning for detection, and GREATER \cite{li2025iron} proposes an adversarial framework to train the detector, both demonstrating strong robustness in cross-domain scenarios. These methods can attain exceptionally high in-domain detection accuracy, but their performance drops sharply when faced with texts from different domains or merely paraphrased. This over-reliance on specific data distributions makes them particularly vulnerable in real-world applications.

\noindent \textbf{Metric-based methods} offer a zero-shot MRTD method that does not require training. The core assumption is that MRT generally exhibit systematic differences from HWT in certain intrinsic properties. Early works primarily focused on statistical features like perplexity, where MRT is expected to have lower perplexity. Recent studies have proposed more refined metrics. For example, DetectGPT \cite{mitchell2023detectgpt} found that MRT are more concentrated in the negative curvature regions of their log-probability function to build an effective discriminator. Based on this, Fast-DetectGPT \cite{bao2023fast} and GLIMPSE \cite{bao2024glimpse} are subsequently proposed to address the detection inefficiency and limited generalization capability of DetectGPT. ImBD \cite{chen2025imitate} proposes the idea of "imitate first, then detect", which further improves detection efficiency. Other methods utilize features like log-rank detectors \cite{su2023detectllm}, n-gram frequencies \cite{yang2023dna}, and grammatical errors \cite{wu2024wrote}. However, the practical applicability of such metrics is often constrained by their underlying assumptions. In particular, many advanced metrics \cite{mitchell2023detectgpt, bao2023fast} require white-box access to the generating model, which is not feasible in real-world scenarios with black-box APIs. Meanwhile, relying solely on macro-level statistical features such as perplexity makes them vulnerable to perturbations, resulting in degraded performance in distinguishing HWT and MRT.

Unlike existing methods that rely on specific learned representations or statistical features, CSDF adopts a content-style dual-view design that models content features from the representation space and style patterns from the distribution space. By leveraging cues from two complementary feature spaces, this design reduces reliance on superficial shortcuts and enables the detector to capture more transferable patterns, thereby improving its robustness.

\section{3. Method}
\subsection{3.1 Problem Formulation}



The task of machine-revised text detection (MRTD) is formulated as
binary classification. Let
$\mathcal{D}=\{(x_i,y_i)\}_{i=1}^{n}$ denote the training set, where
$x_i$ is an input text and $y_i\in\{0,1\}$ is its label, with $y_i=1$
indicating machine-revised text (MRT) and $y_i=0$ indicating
human-written text (HWT). We learn a parameterized detector
$f_\theta:\mathcal{X}\rightarrow[0,1]$, where
$f_\theta(x)$ estimates the probability that $x$ is MRT. The optimal
model parameters are obtained by minimizing the overall training
objective:
\begin{equation}
  \theta^*
  =
  \arg\min_{\theta}
  \mathcal{L}_{\mathrm{total}}(\theta;\mathcal{D}),
\end{equation}
where $\mathcal{L}_{\mathrm{total}}$ jointly optimizes the content and style views. At inference time, the
detector outputs the score $f_{\theta^*}(x)$, which is used for
threshold-based classification.



\subsection{3.2 Framework Overview}
As shown in Figure \ref{fig2}, CSDF is primarily divided into two branches: content and style. The content branch, composed of Hierarchical Content Modeling (HCM) and Content Preference Perception (CPP), operates in the representation space to capture multi-granularity content features from hidden states. In contrast, the style branch, implemented through Style Preference Learning (SPL), operates in the distribution space to identify and characterize style patterns from logits. 

Specifically, HWT and MRT are first fed into GPT-Neo-2.7B \cite{black2021gpt} to obtain hidden states and logits. The two branches then operate in different feature spaces: In the content branch, HCM captures content features at local, mid-range, and global context scopes from the hidden states, whereas CPP reveals the dependencies among features at different granularities, facilitating a more nuanced exploration of the content distinctions. Together, they yield a more informative multi-granularity content representation for distinguishing HWT from MRT; in the style branch, SPL aligns the style pattern distributions between HWT and MRT by optimizing logits and constructs an effective discriminator based on conditional probability curvature. Finally, the text attribution is determined by jointly considering both content features and style patterns as complementary cues.

Notably, the two branches share a single frozen GPT-Neo-2.7B backbone, and each view has a dedicated lightweight LoRA adapter. This decoupled design prevents gradient interference between the two heterogeneous feature spaces during optimization, while enabling their complementary predictions to be effectively integrated for cross-domain and cross-task generalization.

\subsection{3.3 Hierarchical Content Modeling}

As mentioned in Sec. 1, previous methods tend to analyze text using statistical features derived from a single feature space. This reliance can cause detectors to overfit to domain-specific surface artifacts. In contrast, LLMs introduce modifications at levels of textual structure: at the token level (e.g., word substitution), at the clause level (e.g., restructuring of arguments), and at the document level (e.g., shifts in thematic emphasis). This motivates a multi-granularity method that can capture the spectrum of content modifications.

To this end, we introduce hierarchical content modeling (HCM) that operates on the hidden states. Concretely, we instantiate three context scopes—local, mid-range, and global—by progressively expanding the context range: the local scope encodes short-range context within a small window, capturing fine-grained content cues; the mid-range scope models interactions across nearby clauses, capturing medium-range structural patterns; and the global scope aggregates document-level context, capturing high-level thematic information.

Specifically, for detecting text $x$, we first use GPT-Neo-2.7B \cite{black2021gpt} to obtain the final-layer hidden state $h$:

\begin{equation}
  h = T \left( W_e(x) + W_p \right),
\end{equation}

\noindent where $W_e$ and $W_p$ are the token embedding and the position embedding matrix, respectively. $T(\cdot)$ denotes the final transformer layer, which outputs contextualized hidden states.

Accordingly, the three context scopes (local, mid-range, and global) are instantiated to capture content features at progressively coarser granularities. The content representations at each scope can be formally expressed as follows:

\begin{equation}
  a_s = \text{Attn}(h\;;\;M_s),\;s \in \{\text{local}, \text{mid}, \text{global}\},
\end{equation}

\noindent where $M_s$ represents the attention window size for scope $s$. We use windows of progressively increasing sizes to realize three contextual scopes, each capturing content cues at a different granularity. $a_s$ denotes the content features extracted at scope $s$.

After extracting the content features at the three granularity levels, we initially concatenate them along the sequence dimension to form a comprehensive and unified content representation denoted as $a_{f} = [a_{\text{local}}, a_{\text{mid}}, a_{\text{global}}]$. Subsequently, we employ the self-attention mechanism to capture the intricate dependencies between content features at different levels, thereby generating an enhanced fused content representation $\tilde{a}_{f}$:

\begin{equation}
  \tilde{a}_{f} = \text{softmax} \left( \frac{Q_{f} K_{f}^T}{\sqrt{d_k}} \right) V_{f}.
\end{equation}

\noindent where $Q_{f} = a_{f} P_Q$, $K_{f} = a_{f} P_K$, and $V_{f} = a_{f} P_V$, $P_Q$, $P_K$ and $P_V$ are learnable parameters. 

Next, the attention-weighted representations from all context scopes are aggregated additively to form the final unified representation $a_{\text{final}} = a_{\text{local}} + a_{\text{mid}} + a_{\text{global}} + \tilde{a}_{f}$ for classification. The binary cross-entropy loss is employed to optimize the classifier:

\begin{equation}
  \mathcal{L}_{hcm} = -\frac{1}{n} \sum_{i=1}^{n} \left[ y_i \log(p_i) + (1 - y_i) \log(1 - p_i) \right].
\end{equation}

\noindent where $p_i$ is the predicted probability that the $i$-th sample is MRT, and $y_i \in \{0, 1\}$ is its ground-truth label.

HCM enables more precise and fine-grained differentiation between HWT and MRT by modeling content features across local, mid-range, and global context scopes, capturing complementary content cues at different granularities.

\subsection{3.4 Content Preference Perception}
Building upon HCM, we further develop CPP to enhance the distinguishability between HWT and MRT at the content level through contrastive learning in the representation space. CPP introduces two complementary types of loss functions: intra-level loss and inter-level loss, thereby reinforcing the model’s overall ability to perceive and distinguish content representation.

\noindent \textbf{Intra-level loss.} Let $a_k^M$ and $a_k^H$ denote the $k$-th level representations of MRT and HWT, respectively. The intra-level loss is calculated as:

\begin{equation}
  \mathcal{L}_{intra} = \sum_k \left[ \max(0, m - \|a_k^M - a_k^H\|_2)^2 \right],
\end{equation}

\noindent where $\|\cdot\|_2$ is the L2 norm, $m$ denotes a margin hyperparameter that controls the minimum required distance between HWT and MRT. $\mathcal{L}_{intra}$ enables the separation of content features between HWT and MRT at the same level.

\noindent \textbf{Inter-level loss.} To further enhance the content representation capability, inter-level loss imposes additional constraints on the learned content features at different levels both within the same text and across different texts. On the one hand, it penalizes excessive cosine similarity between different granularity levels within the same text to preserve scope-wise specificity. On the other hand, it enforces a minimum margin between HWT and MRT features across levels to enlarge their distributional gap. The unified inter-level loss is formulated as:

\begin{multline}
  \mathcal{L}_{inter} = \sum_{\substack{i,j \\ i \neq j}} \left[ \max \left( 0, \frac{a_i \cdot a_j}{\|a_i\|_2 \cdot \|a_j\|_2} - \beta \right) \right]^2 \\
  + \sum_{i,j} \left[ \max \left( 0, m - \|a_i^M - a_j^H\|_2 \right)^2 \right],
\end{multline}

\noindent where $i, j \in \{\text{local}, \text{mid}, \text{global}\}$, $\beta$ is a cosine similarity threshold, $m$ is a margin hyperparameter, and we obtain the overall CPP loss $\mathcal{L}_{cpp} = \mathcal{L}_{intra} + \mathcal{L}_{inter}$.

CPP not only identifies content differences at the same level but also ensures content discriminability across levels. As a result, CPP significantly improves the model's ability to detect subtle content differences when distinguishing between HWT and MRT.

\subsection{3.5 Style Preference Learning}
To improve the model's ability to recognize MRT, we draw inspiration from ImBD \cite{chen2025imitate} and introduce Style Preference Learning (SPL). In contrast to ImBD, which performs detection solely based on stylistic patterns, SPL is incorporated as the style branch on top of the shared frozen backbone via a dedicated style LoRA adapter, and is optimized alongside the content branch within a unified dual-view framework. Specifically, we calculate the probability distribution based on the hidden state $h$, the formula is as follows:

\begin{equation}
  p_\theta(x^t \mid x^{<t}) = \text{softmax}(h \cdot W_L).
\end{equation}

\noindent where $W_L$ is the weight matrix, and $p_\theta$ is the probability distribution obtained by applying the softmax function to the logits. This probability distribution represents the model's tendency to generate different token candidates, reflecting its "preference" for a particular text style. To measure the consistency between the overall text and the model's style, we accumulate the log probabilities:

\begin{equation}
  L(x) = \sum_{t=1}^{T} \log p_\theta(x^t \mid x^{<t}),
\end{equation}

\noindent where $L(x)$ can be regarded as the style matching degree of the model for the text $x$ composed of $T$ tokens. To enhance the model's sensitivity to the style of MRT, we define the objective function $\mathcal{L}_{spl}$, which encourages the model to assign higher style matching scores to MRT following the training process. Given a training dataset $D$ consisting of sample pairs $(x_M, x_H)$, the optimization objective is as follows:

\begin{equation}
  \mathcal{L}_{spl} = -\mathbb{E}_{(x_M, x_H) \sim \mathcal{D}} \left[ \log \sigma \left( \alpha \cdot \left( L(x_M) - L(x_H) \right) \right) \right].
\end{equation}

\noindent where $\sigma(\cdot)$ is the sigmoid function and $\alpha$ is a scaling coefficient. Following ImBD~\cite{chen2025imitate}, $L(x)$ is anchored against the frozen initial backbone $L_{\text{ref}}(x)$ during optimization, encouraging higher relative style scores for MRT than HWT.

The style conditional probability curvature based on the optimized model $\hat{p}_\theta$ is defined to further measure the stability of the model to style patterns of HWT and MRT:

\begin{equation}
  d(x) = \frac{L(x) - \mathbb{E}_{\tilde{x} \sim q(\tilde{x}\mid x)}[L(\tilde{x})]}{\sqrt{\mathbb{E}_{\tilde{x} \sim q(\tilde{x}\mid x)}[L(\tilde{x})^2] - (\mathbb{E}_{\tilde{x} \sim q(\tilde{x}\mid x)}[L(\tilde{x})])^2}}.
\end{equation}

\noindent where $\tilde{x}$ is the sampled perturbation generated by sampling tokens from the optimized model $\hat{p}_\theta$ while enforcing the content constraints; $q(\tilde{x}\mid x)$ denotes the sampling distribution induced by this procedure, and $d(x)$ reflects the relative difference between the original text and the sampled variants under the optimized model $\hat{p}_\theta$.

SPL effectively aligns the model's logits distribution with the machine style, improving its discriminative ability to distinguish between HWT and MRT.

\subsection{3.6 Classification and Loss}
To obtain the final detection result, we integrate the style patterns from the distribution space with the content features from the representation space. Since the raw curvature $d(x)$ is unbounded and its distribution may vary across datasets, directly combining it with the classifier output $p_i$ can introduce a substantial scale mismatch. To mitigate this issue, we employ a sigmoid-based normalization centered at the optimal decision threshold $t^*$, which smoothly rescales $d(x)$ and aligns the normalized score with the classification boundary:

\begin{equation}
  \hat{d}(x) = \sigma\!\big(d(x) - t^*\big),
\end{equation}

\noindent where $\sigma(\cdot)$ is the sigmoid function and $t^*$ is the optimal threshold selected via Youden's index on the training set (with training-set standard-deviation scaling applied before $\sigma$). The final prediction is then computed by linearly combining both views:

\begin{equation}
  \tilde{p}_i = \omega \cdot \hat{d}(x_i) + (1 - \omega) \cdot p_i,
\end{equation}

\noindent where $\omega$ is a balance factor that controls the relative contribution of the style view and the content view.

The overall training objective jointly optimizes the content and style branches:

\begin{equation}
  \mathcal{L}_{total} = \mathcal{L}_{spl} + \gamma_1 \mathcal{L}_{hcm} + \gamma_2 \mathcal{L}_{cpp},
\end{equation}

\begin{table*}[t!]
  \centering

  \resizebox{\textwidth}{!}{%
  \begin{tabular}{@{}l|c|cccc|cccc|cccc@{}}
    \toprule[1pt]
    \multirow{2}{*}{\textbf{Method}}
    & \multirow{2}{*}{\textbf{Cost}}
    & \multicolumn{4}{c|}{\textbf{GPT-3.5}}
    & \multicolumn{4}{c|}{\textbf{GPT-4o}}
    & \multicolumn{4}{c}{\textbf{GPT-5.6}} \\
    & & \textbf{XSum} & \textbf{Writing} & \textbf{PubMed} & \textbf{Avg.}
      & \textbf{XSum} & \textbf{Writing} & \textbf{PubMed} & \textbf{Avg.}
      & \textbf{XSum} & \textbf{Writing} & \textbf{PubMed} & \textbf{Avg.} \\
    \midrule[0.1pt]

RoBERTa-base
& \textbf{0.07}
& 0.5806 & 0.7225 & 0.4370 & 0.5800
& 0.4921 & 0.4774 & 0.2496 & 0.4064
& 0.4526 & 0.4756 & 0.2913 & 0.4065 \\

RoBERTa-large
& 0.11
& 0.6391 & 0.7236 & 0.4848 & 0.6158
& 0.4782 & 0.4708 & 0.3089 & 0.4193
& 0.4311 & 0.4451 & 0.2934 & 0.3899 \\

Likelihood
& 0.38
& 0.4982 & 0.8788 & 0.5528 & 0.6433
& 0.4396 & 0.8077 & 0.4596 & 0.5690
& 0.6616 & 0.8831 & 0.6284 & 0.7244 \\

Entropy
& 0.35
& 0.6742 & 0.3021 & 0.5662 & 0.5142
& 0.6122 & 0.2802 & 0.5899 & 0.4941
& 0.3226 & 0.1377 & 0.3904 & 0.2836 \\

LogRank
& 0.36
& 0.4711 & 0.8496 & 0.5597 & 0.6268
& 0.4002 & 0.7694 & 0.4472 & 0.5389
& 0.6157 & 0.8536 & 0.6168 & 0.6954 \\

LRR
& 0.41
& 0.4016 & 0.7203 & 0.5629 & 0.5616
& 0.3095 & 0.6214 & 0.4710 & 0.4673
& 0.4645 & 0.6689 & 0.5502 & 0.5612 \\

DNA-GPT$\diamondsuit$
& 35.92
& 0.5338 & 0.8439 & 0.3333 & 0.5703
& 0.4974 & 0.7478 & 0.3151 & 0.5201
& 0.5568 & 0.7720 & 0.3758 & 0.5682 \\

NPR$\diamondsuit$
& 111.99
& 0.5659 & 0.8786 & 0.4246 & 0.6230
& 0.5065 & 0.8444 & 0.3740 & 0.5750
& 0.6701 & 0.8924 & 0.4477 & 0.6701 \\

DetectGPT$\diamondsuit$
& 111.33
& 0.6343 & 0.8793 & 0.5608 & 0.6915
& 0.6217 & 0.8771 & 0.5612 & 0.6867
& 0.7457 & 0.8980 & 0.5889 & 0.7442 \\

Fast-DetectGPT
& 0.72
& 0.7312 & 0.9304 & 0.7182 & 0.7933
& 0.6293 & 0.8324 & 0.6175 & 0.6931
& 0.5492 & 0.7626 & 0.5859 & 0.6326 \\

ImBD
& 0.72
& 0.9853
& \textbf{0.9863}
& 0.8576
& 0.9431
& 0.9500
& 0.9461
& 0.7594
& 0.8852
& \textbf{0.9127}
& \textbf{0.9444}
& 0.6100
& 0.8224 \\

\midrule[0.1pt]

\textbf{CSDF (Ours)}
& 0.77
& \textbf{0.9928} & 0.9808 & \textbf{0.9124} & \textbf{0.9620}
& \textbf{0.9916} & \textbf{0.9687} & \textbf{0.9445} & \textbf{0.9683}
& 0.9032 & 0.9098 & \textbf{0.8600} & \textbf{0.8910} \\

    \bottomrule[1pt]
  \end{tabular}%
  }

  \resizebox{\textwidth}{!}{%
  \begin{tabular}{@{}l|c|cccc|cccc|cccc@{}}
    \toprule[1pt]
    \multirow{2}{*}{\textbf{Method}}
    & \multirow{2}{*}{\textbf{Cost}}
    & \multicolumn{4}{c|}{\textbf{Claude-sonnet-5}}
    & \multicolumn{4}{c|}{\textbf{Gemini-3.5}}
    & \multicolumn{4}{c}{\textbf{Grok-4.5}} \\
    & & \textbf{XSum} & \textbf{Writing} & \textbf{PubMed} & \textbf{Avg.}
      & \textbf{XSum} & \textbf{Writing} & \textbf{PubMed} & \textbf{Avg.}
      & \textbf{XSum} & \textbf{Writing} & \textbf{PubMed} & \textbf{Avg.} \\
    \midrule[0.1pt]

RoBERTa-base & \textbf{0.07}
& 0.5150 & 0.3726 & 0.0285 & 0.3054
& 0.4254 & 0.3668 & 0.0156 & 0.2693
& 0.4875 & 0.3225 & 0.1521 & 0.3207 \\

RoBERTa-large & 0.11
& 0.2470 & 0.2231 & 0.0453 & 0.1718
& 0.2624 & 0.3319 & 0.0427 & 0.2123
& 0.2969 & 0.3207 & 0.1519 & 0.2565 \\

Likelihood & 0.38
& 0.3125 & 0.6653 & 0.4358 & 0.4712
& 0.4422 & 0.7516 & 0.5714 & 0.5884
& 0.2118 & 0.5259 & 0.2632 & 0.3336 \\

Entropy & 0.35
& 0.6637 & 0.2879 & 0.5601 & 0.5039
& 0.4608 & 0.2236 & 0.4099 & 0.3648
& 0.6952 & 0.3707 & 0.6498 & 0.5719 \\

LogRank & 0.36
& 0.2798 & 0.6123 & 0.4436 & 0.4452
& 0.3680 & 0.6717 & 0.5291 & 0.5229
& 0.1678 & 0.4505 & 0.2458 & 0.2880 \\

LRR & 0.41
& 0.2244 & 0.4393 & 0.4833 & 0.3823
& 0.1918 & 0.3952 & 0.4000 & 0.3290
& 0.0927 & 0.2457 & 0.2344 & 0.1909 \\

DNA-GPT$\diamondsuit$ & 35.92
& 0.3565 & 0.6224 & 0.0215 & 0.3335
& 0.6697 & 0.8256 & 0.0151 & 0.5035
& 0.2157 & 0.4416 & 0.1004 & 0.2526 \\

NPR$\diamondsuit$ & 111.99
& 0.7014 & 0.8473 & 0.4404 & 0.6630
& 0.5174 & 0.7895 & 0.4179 & 0.5749
& 0.4844 & 0.7789 & 0.3056 & 0.5230 \\

DetectGPT$\diamondsuit$ & 111.33
& 0.8728
& 0.8587
& \textbf{0.8807}
& 0.8707
& 0.4903
& 0.6682
& 0.8942
& 0.6842
& 0.6423
& 0.8089
& 0.5238
& 0.6583 \\

Fast-DetectGPT & 0.72
& 0.4096 & 0.4860 & 0.4561 & 0.4506
& 0.4084 & 0.6171 & 0.5452 & 0.5236
& 0.2411 & 0.3562 & 0.2536 & 0.2836 \\

ImBD & 0.72
& 0.8920
& 0.8463
& 0.1484
& 0.6289
& 0.9183
& 0.8952
& 0.1170
& 0.6435
& 0.8599
& 0.7758
& 0.2586
& 0.6314 \\

\midrule[0.1pt]

\textbf{CSDF (Ours)}
& 0.77
& \textbf{0.9811} & \textbf{0.9049} & 0.8385 & \textbf{0.9082}
& \textbf{0.9925} & \textbf{0.9748} & \textbf{0.9264} & \textbf{0.9646}
& \textbf{0.9781} & \textbf{0.9320} & \textbf{0.8992} & \textbf{0.9364} \\

    \bottomrule[1pt]
  \end{tabular}%
  }
    \caption{
    Detection results on texts polished by closed-source models
    (GPT-3.5, GPT-4o, GPT-5.6, Gemini-3.5, Claude-sonnet-5, and Grok-4.5).
    The best results are highlighted in \textbf{bold}.
    NPR and DetectGPT leverage T5-3B~\cite{raffel2020exploring}
    for generating perturbations, while Fast-DetectGPT utilizes
    GPT-J~\cite{wang2021gpt} as a surrogate model.
    $\diamondsuit$ denotes methods that require multiple model
    invocations, resulting in increased computational complexity.
  }
  \label{table1}
\end{table*}

\noindent where $\mathcal{L}_{spl}$ guides the model to learn style patterns from the distribution space, while $\mathcal{L}_{hcm}$ and $\mathcal{L}_{cpp}$ enhance the model's ability to capture multi-granularity content features from the representation space. $\gamma_1$ and $\gamma_2$ are used to control the relative importance of the constraint conditions. By minimizing $\mathcal{L}_{total}$, the model receives gradients from both views, enabling the representation space and the distribution space to mutually benefit through end-to-end optimization.

\section{4. Experiments}

\subsection{4.1 Experimental Settings}

For evaluation, we follow the experimental setup of ImBD, using public datasets including news articles (XSum \cite{narayan2018don}), Wikipedia (SQuAD \cite{rajpurkar2016squad}), story writing (WritingPrompts \cite{fan2018hierarchical}, abbreviated as "Writing"), and PubMedQA \cite{jin2019pubmedqa} (biomedical-research question-answering). We then perform four tasks (polish, generate, expand, and rewrite) on the four datasets using models from four open-source model families (Qwen2-7B \cite{team2024qwen2}, Llama3-8B \cite{llama3}, Mistral-7B \cite{jiang2023mistral7b}, and DeepSeek-7B \cite{bi2024deepseek}), along with six closed-source models from four model families (GPT-3.5 \cite{chatgpt}, GPT-4o \cite{openai2024gpt4}, GPT-5.6 \cite{openai2026gpt56}, Claude-sonnet-5 \cite{anthropic2026sonnet5}, Gemini-3.5 \cite{kavukcuoglu2026gemini35}, and Grok-4.5 \cite{spacexai2026grok45modelcard}).

\subsection{4.2 Main Results}
We compare training-based and metric-based methods to highlight the generalization of CSDF. \textbf{Training-based methods} include RoBERTa-base \cite{liu2019roberta} and RoBERTa-large \cite{liu2019roberta}, which are trained on text datasets of up to 160GB, as well as the commercially trained detector GPT-Zero \cite{tian2023gptzero} on large-scale datasets. \textbf{Metric-based methods} include Likelihood \cite{ippolito2019automatic} (average log probability), LogRank \cite{solaiman2019release} (average log of ranks in descending order by probabilities), Entropy \cite{gehrmann2019gltr} (mean token entropy of the predictive distribution), LRR \cite{su2023detectllm} (an amalgamation of log probability and log-rank), NPR \cite{su2023detectllm} (normalized perturbed log-rank), DNA-GPT \cite{yang2023dna} (divergent N-Gram Analysis), DetectGPT \cite{mitchell2023detectgpt}, Fast-DetectGPT \cite{bao2023fast}, and ImBD \cite{chen2025imitate}. 

\noindent \textbf{Training efficiency and inference time.} As shown in Table \ref{table1}, CSDF achieves exceptional performance while maintaining high computational efficiency overall. Specifically, in terms of training efficiency, CSDF requires only 2 epochs to train 500 sample pairs on an A6000 (48GB) GPU, with each epoch taking approximately 240 seconds, resulting in a total training time of 480.4 seconds. This performance is significantly superior to traditional training-based methods (e.g., RoBERTa series); In terms of inference time, CSDF has an inference cost of 650 words/0.77 seconds per instance, achieving competitive results compared to ImBD and Fast-DetectGPT, while delivering superior performance. This favorable trade-off between effectiveness and inference efficiency demonstrates the practical feasibility of CSDF.

\begin{table}[t!]
    \small
    \centering
        \begin{tabular}{c|cccc}
        \toprule[1.0pt]
        \textbf{Method} & \textbf{XSum} & \textbf{Writing} & \textbf{PubMed} & \textbf{Avg.} \\ \midrule[0.1pt]
        GPT-Zero         & 0.9542        & 0.9711           & 0.8800          & 0.9351        \\
        \textbf{CSDF (Ours)}     & \textbf{0.9928} & \textbf{0.9808} & \textbf{0.9124} & \textbf{0.9620}        \\
        \bottomrule[1.0pt]
        \end{tabular}
    \caption{Comparison with GPT-Zero.}  
    \label{table2}
\end{table}

\begin{table}[t!]
\small
\centering
\setlength{\tabcolsep}{2pt} 

\begin{tabular}{l|cccc|c}
\toprule[1.0pt]
\textbf{Method} & \textbf{Qwen2} & \textbf{Llama-3} & \textbf{Mistral} & \textbf{DeepSeek} & \textbf{Avg.} \\
\midrule[0.1pt]
Likelihood      & 0.4121 & 0.6861 & 0.5881 & 0.6887 & 0.5938 \\
Entropy         & 0.6819 & 0.5546 & 0.5741 & 0.4923 & 0.5757 \\
LogRank         & 0.3778 & 0.6581 & 0.5498 & 0.6710 & 0.5642 \\
LRR             & 0.3025 & 0.5519 & 0.4299 & 0.6010 & 0.4713 \\
DNA-GPT         & 0.5021 & 0.6809 & 0.6091 & 0.7031 & 0.6238 \\
NPR             & 0.5388 & 0.7186 & 0.5988 & 0.6551 & 0.6278 \\
DetectGPT       & 0.6193 & 0.7706 & 0.6826 & 0.7160 & 0.6971 \\
Fast-DetectGPT  & 0.7323 & 0.8870 & 0.8164 & 0.8687 & 0.8261 \\
ImBD            & 0.9338 & 0.9759 & 0.9455 & 0.9567 & 0.9530 \\
\midrule[0.1pt]
\textbf{CSDF (Ours)} & \textbf{0.9936} & \textbf{0.9880} & \textbf{0.9866} & \textbf{0.9693} & \textbf{0.9844} \\
\bottomrule[1.0pt]
\end{tabular}
\caption{The average AUROC of open-source model polished text on XSum, SQuAD, and Writing datasets. Qwen2, Mistral, and DeepSeek are 7B models; Llama-3 is 8B.} 
\label{table3}
\end{table}

\noindent \textbf{Experimental results on closed-source models.} We evaluate CSDF on texts polished by six closed-source LLMs (GPT-3.5, GPT-4o, GPT-5.6, Claude-sonnet-5, Gemini-3.5, and Grok-4.5). As reported in Table~\ref{table1}, CSDF consistently achieves the highest average AUROC across all six generators, surpassing ImBD by 17.93 percentage points on average---and by 6.86, 27.93, 32.11, and 30.50 points on GPT-5.6, Claude-sonnet-5, Gemini-3.5, and Grok-4.5, respectively. The advantage is most salient on PubMed, where domain-induced distribution shifts severely degrade single-view statistical detectors, whereas CSDF retains strong transferability through complementary content-style modeling. While DetectGPT marginally outperforms CSDF on Claude-sonnet-5 PubMed, it incurs over two orders of magnitude higher inference latency. Moreover, Table~\ref{table2} presents the comparison with the commercial detector GPT-Zero on GPT-3.5 polished texts, where CSDF outperforms GPT-Zero across all three domains, underscoring its cross-domain robustness and efficiency.

\noindent \textbf{Experimental results on open-source models.} To further evaluate the generalizability of CSDF, we conduct extensive evaluations across four widely used open-source models (Qwen2-7B, Llama-3-8B, Mistral-7B, and DeepSeek-7B). As shown in Table \ref{table3}, CSDF achieves the best performance across all four models, with an average AUROC of 0.9844. Specifically, CSDF obtains AUROC scores of 0.9936, 0.9880, 0.9866, and 0.9693 on Qwen2, Llama-3, Mistral, and DeepSeek, respectively. Its consistently strong performance across different model families demonstrates its robustness to variations in model-specific generation patterns. These results suggest that CSDF does not overfit to the generation style of any particular model; instead, it learns generalizable content and style cues that effectively distinguish MRT from HWT across diverse model families.

\begin{table}[t!]
\small
\centering
\setlength{\tabcolsep}{5pt} 
\begin{tabular}{l|cccc}
\toprule[1.0pt]
\multirow{2}{*}{Strategy} & \multicolumn{4}{c}{\textbf{Avg. over 4 LLMs}} \\
& XSum & Writing & PubMed & \textbf{Avg.} \\
\midrule[0.1pt]
w/o Content        & 0.9400 & 0.8985 & 0.7882 & 0.8755 \\
w/o Style            & 0.9777 & 0.9213 & \textbf{0.9136} & 0.9375 \\
w/o CPP            & 0.9837 & 0.9352 & 0.8629 & 0.9273 \\
\midrule[0.1pt]
Local only         & 0.9847 & 0.9449 & 0.8408 & 0.9235 \\
Mid-range only     & 0.9808 & 0.9049 & 0.8732 & 0.9196 \\
Global only        & 0.9776 & 0.9209 & 0.8734 & 0.9239 \\
Fusion only        & 0.9795 & 0.9263 & 0.8812 & 0.9290 \\
\midrule[0.1pt]
w/o Inter-loss     & 0.9735 & 0.9088 & 0.8641 & 0.9155 \\
w/o Intra-loss     & 0.9840 & 0.9056 & 0.8768 & 0.9222 \\
\midrule[0.1pt]
\textbf{CSDF (Ours)} & \textbf{0.9858} & \textbf{0.9451} & 0.9022 & \textbf{0.9444} \\
\bottomrule[1.0pt]
\end{tabular}
\caption{Ablation results (AUROC) averaged over texts polished by four closed-source LLMs (GPT-4o, Claude-sonnet-5, Gemini-3.5, and Grok-4.5), covering core modules, single HCM context scopes, and individual CPP loss terms.}
\label{table4}
\end{table}

\subsection{4.3 Ablation Study}

Table~\ref{table4} reports the ablation results averaged over GPT-4o, Claude-sonnet-5, Gemini-3.5, and Grok-4.5.

\noindent \textbf{Dual-view complementarity.} Removing the content branch degrades average AUROC by 6.89 points, with the largest drop of 11.40 points on PubMed. Removing the style branch lowers overall AUROC to 0.9375 and reduces Writing performance by 2.38 points, verifying the complementarity of the two views.

\noindent \textbf{Multi-granularity modeling.} Restricting HCM to any single context scope—Local, Mid-range, Global, or Fusion only—yields average AUROCs between 0.9196 and 0.9290, trailing the full model at 0.9444 by 1.54 to 2.48 points and confirming the necessity of multi-granularity aggregation.

\noindent \textbf{CPP objectives.} Omitting CPP lowers average AUROC by 1.71 points and drops PubMed by 3.93 points. Retaining only a single loss term degrades performance even further, reaching 0.9155 without the inter-level loss and 0.9222 without the intra-level loss, which demonstrates that both objectives act synergistically.

\section{5. Conclusion}
This work proposes a novel content-style dual-view framework (\textbf{CSDF}) to effectively distinguish between human-written text (HWT)  and machine-revised text (MRT). CSDF models text through two complementary views in different feature spaces: \textbf{content} (\textit{"what is written"}) extracts semantic features from the representation space, while \textbf{style} (\textit{"how it is written"}) captures token-level generation preferences from the distribution space. (1) In the content view, Hierarchical Content Modeling (HCM) captures content features at multiple granularities through local, mid-range, and global context scopes. Subsequently, Content Preference Perception (CPP) separates and aggregates content representations across different granularities, improving its generalization ability in complex scenarios; (2) In the style view, Style Preference Learning (SPL) aligns the style pattern distribution of MRT, enabling the model to accurately capture the subtle style differences between HWT and MRT. Experimental results on four benchmark datasets demonstrate that CSDF, trained with only 500 pairs of samples, significantly outperforms existing methods and commercial tools (GPT-Zero), thereby validating its effectiveness and generalization capabilities.

\section*{Acknowledgments}
This work was supported by the Guangdong Provincial Science and Technology Plan Program (Grant No. 2026A0505020038), National Nature Science Foundation of China under Grant 62502551, and Guangdong Basic and The Pearl River Talent Recruitment Program under Grant 2024QN11X150.

\bibliography{aaai2027}

\appendix

\section{A. Implementation details}
\noindent \textbf{Datasets.} For training, we use the same dataset as ImBD \cite{chen2025imitate}. The dataset consists of 500 paragraphs manually collected at random from diverse sources on the internet, all of which were published before 2019. Each paragraph is approximately 300 words long and covers multiple topics: 57.3\% academic papers, 2.1\% homework, 14.2\% blogs, and 4\% letters and emails. These paragraphs are then polished using GPT-3.5-turbo to generate 500 pairs of HWT and MRT. We use it for model training.

\noindent \textbf{Hyperparameters.} We adopt EleutherAI's GPT-Neo-2.7B as the frozen backbone for extracting both logits and hidden states (hidden dimension 2{,}560), equipped with two view-specific LoRA adapters (rank 8, alpha 32, dropout 0.1) for the content and style branches. The model is trained for 2 epochs on 500 sample pairs with a learning rate of $1 \times 10^{-4}$ and random seed 42. The loss balancing weights are set to $\gamma_1 = 0.3$ and $\gamma_2 = 0.5$, and the view-fusion weight is set to $\omega = 0.3$. All experiments are conducted on Ubuntu 20.04 with a single NVIDIA A6000 GPU.

\noindent \textbf{Evaluation metrics.} Area under the receiver operating characteristic curve (AUROC) is our primary evaluation metric. It provides a comprehensive assessment of the model's overall performance across different classification thresholds.

\section{B. Sensitivity analysis}
\label{b.1}

\begin{table*}[t]
\small
\centering
\setlength{\tabcolsep}{4.5pt}
\begin{tabular}{l|ccccccccccc}
\toprule[1.0pt]
& $\omega=0$ & $\omega=0.1$ & $\omega=0.2$ & $\omega=0.3$ & $\omega=0.4$ & $\omega=0.5$ & $\omega=0.6$ & $\omega=0.7$ & $\omega=0.8$ & $\omega=0.9$ & $\omega=1.0$ \\
\midrule[0.1pt]
XSum          & 0.9777          & \textbf{0.9878} & 0.9870 & 0.9858 & 0.9845 & 0.9832          & 0.9822          & 0.9808 & 0.9775 & 0.9696 & 0.9400 \\
Writing       & 0.9213          & 0.9385          & 0.9428 & 0.9451 & 0.9461 & \textbf{0.9470} & \textbf{0.9470} & 0.9466 & 0.9440 & 0.9361 & 0.8985 \\
PubMed        & \textbf{0.9136} & 0.9112          & 0.9064 & 0.9022 & 0.8988 & 0.8957          & 0.8921          & 0.8886 & 0.8792 & 0.8491 & 0.7882 \\
\midrule[0.1pt]
\textbf{Avg.} & 0.9375          & \textbf{0.9458} & 0.9454 & 0.9444 & 0.9431 & 0.9420          & 0.9404          & 0.9387 & 0.9336 & 0.9182 & 0.8755 \\
\bottomrule[1.0pt]
\end{tabular}
\caption{Sensitivity analysis of $\omega$ averaged over texts polished by four closed-source LLMs (GPT-4o, Claude-sonnet-5, Gemini-3.5, and Grok-4.5) across XSum, Writing, and PubMed.}
\label{table7}
\end{table*}

\noindent \textbf{Hyperparameter $\omega$.} Table~\ref{table7} presents a sensitivity analysis of the view-fusion weight $\omega$, averaged over texts polished by four closed-source LLMs across XSum, Writing, and PubMed. As $\omega$ increases from 0 to small-to-moderate values, the average AUROC rises from 0.9375 to a peak of 0.9458 at $\omega = 0.1$ and remains consistently high at 0.9444 for $\omega = 0.3$, confirming that incorporating the style view provides complementary discriminative evidence beyond the content view alone. Across domains, the optimal balance reflects distinct linguistic characteristics: XSum peaks at $\omega = 0.1$ with an AUROC of 0.9878, and Writing benefits substantially from stylistic cues, improving from 0.9213 at $\omega = 0$ to a peak of 0.9470 at $\omega = 0.5$--$0.6$. In contrast, PubMed relies more heavily on semantic content, attaining its highest AUROC of 0.9136 at $\omega = 0$ and experiencing the steepest degradation to 0.7882 as $\omega$ approaches 1.0, where discarding content representations removes domain-specialized semantic cues. Similarly, relying exclusively on either extreme degrades overall performance, with the style-only setting at $\omega = 1.0$ falling to 0.8755 and the content-only setting at $\omega = 0$ trailing at 0.9375, demonstrating that both feature spaces are structurally necessary for robust cross-domain detection. Crucially, the average AUROC stays within a narrow band of 0.9420 to 0.9458 across $\omega \in [0.1, 0.5]$, indicating low sensitivity to hyperparameter tuning and validating $\omega = 0.3$ as a well-balanced default across diverse domains.

\begin{table}[t!]
    \small
    \setlength{\tabcolsep}{2.5pt}
    \centering
        \begin{tabular}{l|cccc}
        \toprule[1.0pt]
        \textbf{Method} & \textbf{Spanish} & \textbf{Portuguese} & \textbf{Chinese} & \textbf{Avg.}\\ \midrule[0.1pt]
        Likelihood & 0.6423 & 0.5580 & 0.8129 & 0.6711 \\ 
        Entropy & 0.4209 & 0.4918 & 0.2381 & 0.3836 \\ 
        LogRank & 0.6212 & 0.5414 & 0.8118 & 0.6581 \\ 
        LRR & 0.5110 & 0.7354 & 0.4720 & 0.5728 \\ 
        DNA-GPT & 0.5350 & 0.4313 & - & - \\ 
        NPR & 0.6632 & 0.6452 & 0.5001 & 0.6028 \\ 
        DetectGPT & 0.3820 & 0.3750 & 0.5001 & 0.4190 \\ 
        Fast-DetectGPT & 0.6627 & 0.5445 & 0.8060 & 0.6711 \\ 
        ImBD & 0.8369 & 0.8333 & 0.8717 & 0.8473 \\
        \midrule[0.1pt]
        \textbf{CSDF (Ours)} & \textbf{0.9435} & \textbf{0.9552} & \textbf{0.8914} & \textbf{0.9300} \\ 
        \bottomrule[1.0pt]
        \end{tabular}
    \caption{Performance across different languages. ``-'' indicates the model fails on this language.}
    \label{table5}
\end{table}

\begin{figure}[b!]  
    \centering  
    \includegraphics[width=1\linewidth]{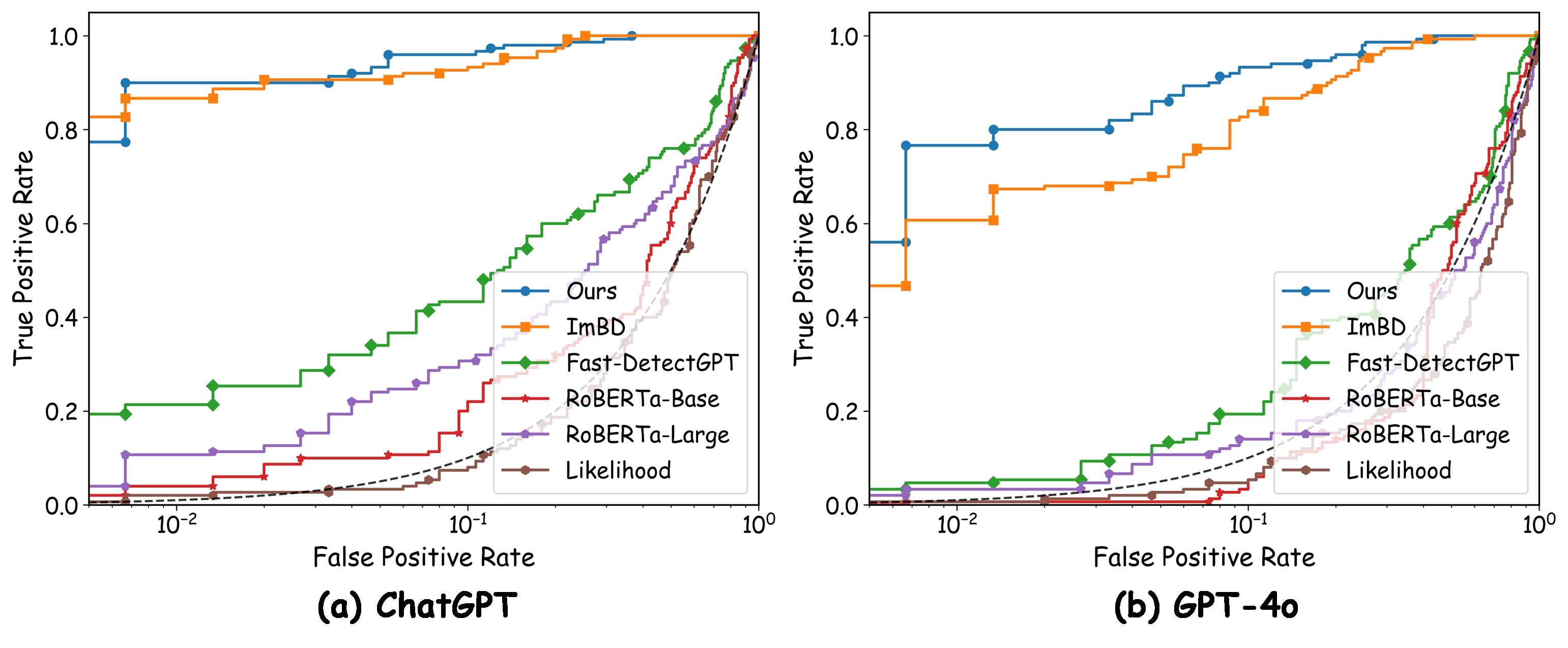}
    \caption{Evaluate the log scale of ROC curves on the polished task (XSum), where the black dashed line represents a random classifier.}
    \label{fig3}
\end{figure}

\section{C. Generalization analysis}

\noindent \textbf{AUROC curve analysis.} Figure \ref{fig3} shows the AUROC curves of CSDF and several baselines on ChatGPT- and GPT-4o-modified texts. CSDF consistently maintains a higher true positive rate at lower false positive rates across both settings. In contrast, methods such as ImBD, Fast-DetectGPT, and RoBERTa-based models perform worse, indicating weaker generalization across different models. These results highlight the superior generalization ability of CSDF in distinguishing HWT from MRT.

\begin{table}[t!]
\centering
\setlength{\tabcolsep}{1pt} 
\begin{tabular}{l|ccccc}
\toprule[1.0pt]
\multirow{2}{*}{\textbf{Method}} & \multicolumn{4}{c}{\textbf{Tasks}} & \multirow{2}{*}{\textbf{Avg.}} \\
& \textbf{Rewrite} & \textbf{Expand} & \textbf{Polish} & \textbf{Generate} &  \\
\midrule[0.1pt]
Likelihood & 0.4073 & 0.4564 & 0.6039 & 0.8939 & 0.5904 \\
Entropy & 0.5840 & 0.6629 & 0.5431 & 0.4129 & 0.5507 \\
LogRank & 0.3868 & 0.4273 & 0.5864 & 0.8925 & 0.5732 \\
LRR & 0.3488 & 0.3581 & 0.5183 & 0.8541 & 0.5198 \\
DNA-GPT & 0.4101 & 0.4901 & 0.5847 & 0.8931 & 0.5945 \\
NPR & 0.3606 & 0.5139 & 0.5673 & 0.8541 & 0.5740 \\
DetectGPT & 0.4060 & 0.6000 & 0.6615 & 0.8985 & 0.6415 \\
Fast-DetectGPT & 0.4499 & 0.7159 & 0.7989 & 0.9706 & 0.7338 \\
ImBD & 0.8713 & 0.9748 & 0.9701 & \textbf{0.9996} & 0.9540 \\
\textbf{CSDF (Ours)} & \textbf{0.9472} & \textbf{0.9915} & \textbf{0.9936} & 0.9913 & \textbf{0.9809} \\
\bottomrule[1.0pt]
\end{tabular}
\caption{Performance across different tasks on the XSum. We measure it using the average ROC of six LLMs.}  
\label{table6}
\end{table}

\begin{figure*}[t!]
    \centering
    \begin{minipage}{0.45\textwidth}
          \includegraphics[width=1\linewidth]{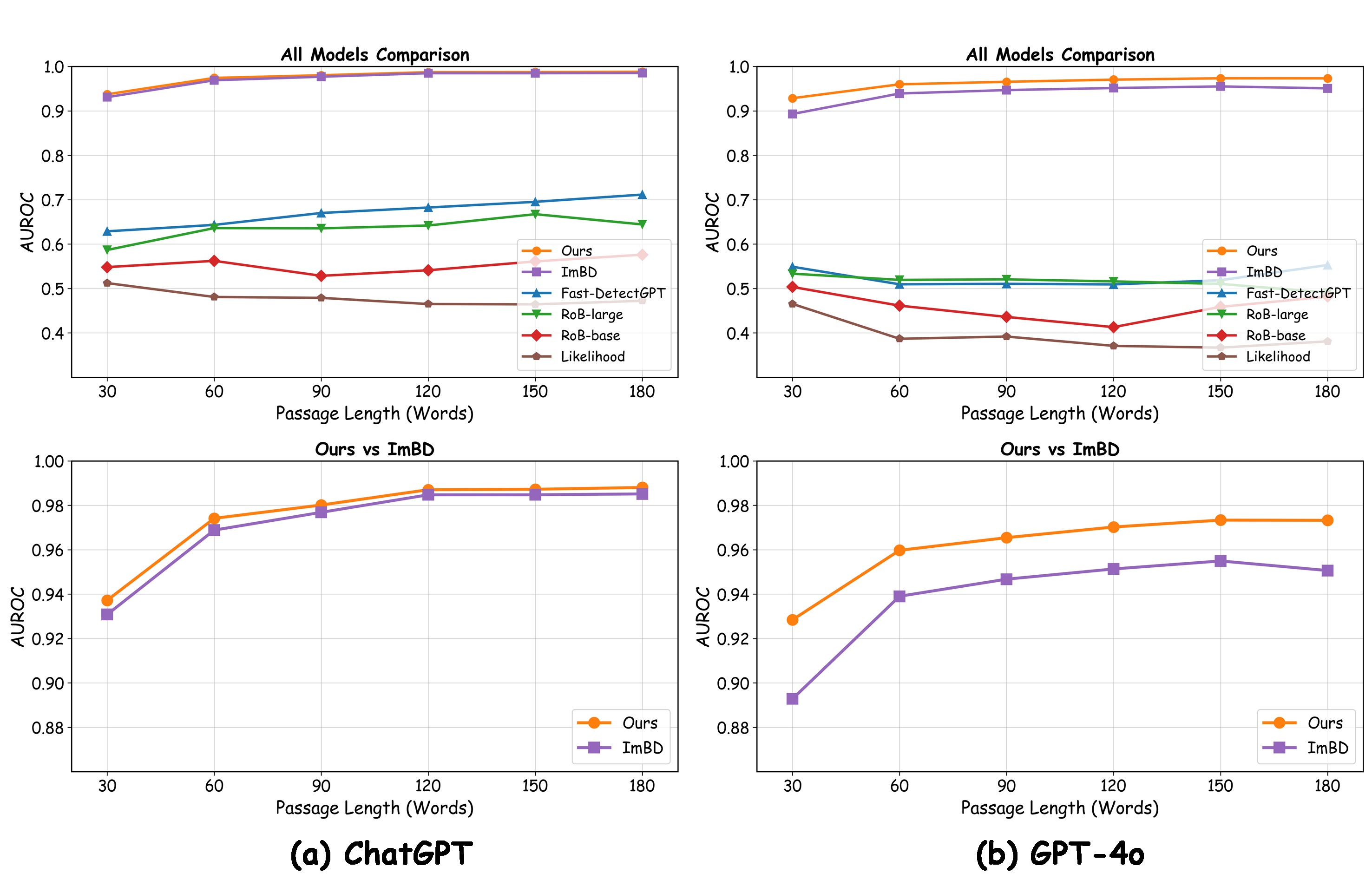}
          \caption{Performance evaluation of AUROC for different length texts (30 to 180 words) in polishing tasks (XSum).}
          \label{fig5}
    \end{minipage}
   \hspace{2em}
    \begin{minipage}{0.45\textwidth}
      \centering
          \includegraphics[width=1\linewidth]{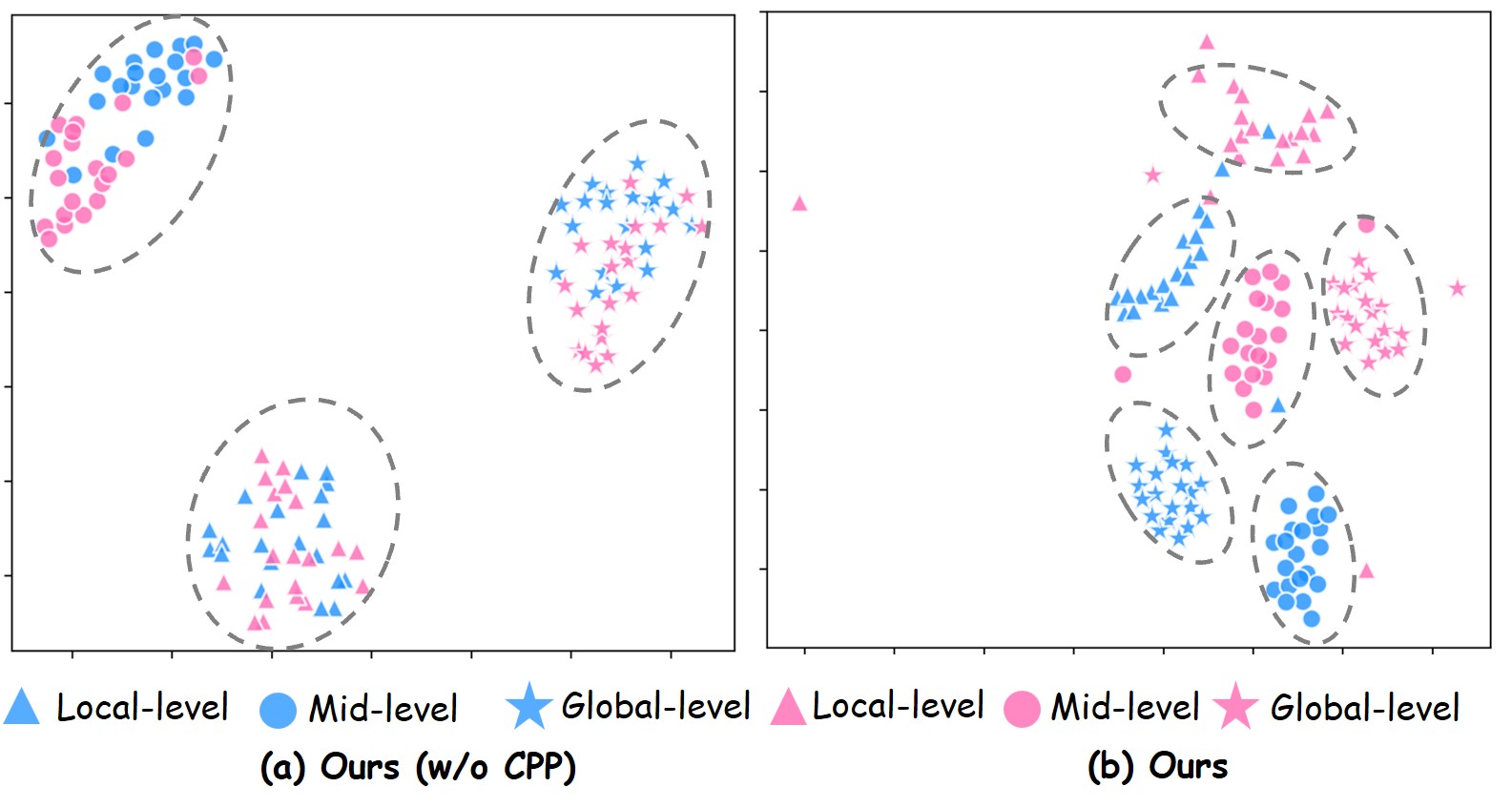}
          \caption{t-SNE visualization of the distribution of three levels (local, mid-range, and global) in the feature space. We sampled 20 typical samples for visualization.}
          \label{fig6}
    \end{minipage}
\end{figure*}

\noindent \textbf{Cross-domain and cross-lingual generalization.} We evaluate the cross-lingual capability of CSDF on Spanish, Portuguese, and Chinese. As shown in Table~\ref{table5}, CSDF achieves the highest AUROC across all three languages, reaching an average AUROC of 0.9300 and surpassing ImBD by 8.27 percentage points overall, with gains of 10.66, 12.19, and 1.97 percentage points on Spanish, Portuguese, and Chinese, respectively. These results demonstrate the strong generalization of CSDF across multilingual settings.

\noindent \textbf{Cross-task generalization.} We further evaluate the generalization of CSDF across four tasks: Rewrite, Expand, Polish, and Generate. As shown in Table \ref{table6}, detection difficulty varies with the degree of text modification: Generate is the easiest, while Rewrite and Polish are more challenging because the original theme is largely preserved. CSDF performs strongly across all tasks and achieves the best result on the most challenging Rewrite task, with an AUROC of 0.9472. These results demonstrate the robustness of CSDF in diverse human-AI collaboration scenarios.

\noindent \textbf{Performance comparison of texts of different lengths.} Figure \ref{fig5} shows detection performance across passage lengths on XSum under the polishing task. AUROC increases with length and gradually saturates, indicating that additional context provides more reliable evidence. Across all length bins, CSDF achieves the best performance with limited variance, demonstrating strong robustness to length variation. Compared with ImBD, CSDF maintains a consistent advantage throughout, especially on shorter passages under GPT-4o. Overall, these results suggest that CSDF provides more robust and length-insensitive evidence for polished-text detection.

\noindent \textbf{t-SNE visualization.} We further analyze the effect of CPP through t-SNE visualization. As shown in Figure \ref{fig6}, removing CPP leads to looser feature grouping and more cross-level overlap, suggesting that hierarchical representations remain partially entangled. In contrast, CSDF produces more compact and better-separated features at each granularity, with a clearer inter-level structure. This indicates that CPP enhances the discriminability and organization of content representations, thereby providing more reliable content cues for detection.

\section{D. Additional results}
\label{e.1}


\begin{table*}[t!]
  \centering
  \resizebox{\textwidth}{!}{%
  \begin{tabular}{@{}l|ccccc|ccccc@{}}
    \toprule[1pt]
    \multirow{2}{*}{\textbf{Method}}
    & \multicolumn{5}{c|}{\textbf{Claude-sonnet-5}}
    & \multicolumn{5}{c}{\textbf{GPT-5.6}}\\
    & \textbf{XSum} & \textbf{Writing} & \textbf{PubMed} & \textbf{SQuAD} & \textbf{Avg.} & \textbf{XSum} & \textbf{Writing} & \textbf{PubMed} & \textbf{SQuAD} & \textbf{Avg.} \\
    \midrule[0.1pt]

RoBERTa-base
& 0.4783 & 0.3430 & 0.0053 & 0.3582 & 0.2962
& 0.4860 & 0.4676 & 0.2476 & 0.4209 & 0.4055 \\

RoBERTa-large
& 0.2361 & 0.1908 & 0.0172 & 0.1206 & 0.1412
& 0.4359 & 0.3935 & 0.2195 & 0.3402 & 0.3473 \\

Likelihood
& 0.3829 & 0.7671 & 0.6281 & 0.4438 & 0.5555
& 0.6843 & 0.8155 & 0.6844 & 0.6674 & 0.7129 \\

Entropy
& 0.6336 & 0.2544 & 0.4161 & 0.6000 & 0.4760
& 0.2885 & 0.1757 & 0.3652 & 0.3628 & 0.2980 \\

LogRank
& 0.3716 & 0.7382 & 0.6331 & 0.4408 & 0.5459
& 0.6512 & 0.7892 & 0.6882 & 0.6447 & 0.6933 \\

LRR
& 0.3475 & 0.6273 & 0.6236 & 0.4295 & 0.5070
& 0.5282 & 0.6632 & 0.6591 & 0.5471 & 0.5994 \\

DNA-GPT$\diamondsuit$
& 0.5288 & 0.7749 & 0.0195 & 0.6152 & 0.4846
& 0.5672 & 0.7042 & 0.1988 & 0.6332 & 0.5259 \\

NPR$\diamondsuit$
& 0.4943 & 0.7517 & 0.3988 & 0.4935 & 0.5346
& 0.5779 & 0.7690 & 0.4092 & 0.5540 & 0.5775 \\

DetectGPT$\diamondsuit$
& 0.6745 & 0.6982 & 0.8661 & 0.6286 & 0.7168
& 0.6753 & 0.8134 & 0.5965 & 0.6611 & 0.6866 \\

Fast-DetectGPT
& 0.5716 & 0.6961 & 0.6845 & 0.6546 & 0.6517
& 0.5598 & 0.7248 & 0.6535 & 0.6556 & 0.6484 \\

ImBD
& 0.8893 & \textbf{0.9039} & 0.4932 & 0.7998 & 0.7716
& 0.8802 & 0.8558 & 0.6417 & 0.8274 & 0.8013 \\

\midrule[0.1pt]

\textbf{CSDF (Ours)}
& \textbf{0.9761} & 0.8925 & \textbf{0.9718} & \textbf{0.9245} & \textbf{0.9412}
& \textbf{0.8850} & \textbf{0.8784} & \textbf{0.8645} & \textbf{0.8861} & \textbf{0.8785} \\

    \bottomrule[1pt]
  \end{tabular}%
  }

  \vspace{5pt}

  \resizebox{\textwidth}{!}{%
  \begin{tabular}{@{}l|ccccc|ccccc@{}}
    \toprule[1pt]
    \multirow{2}{*}{\textbf{Method}}
    & \multicolumn{5}{c|}{\textbf{Gemini-3.5}}
    & \multicolumn{5}{c}{\textbf{Grok-4.5}}\\
    & \textbf{XSum} & \textbf{Writing} & \textbf{PubMed} & \textbf{SQuAD} & \textbf{Avg.} & \textbf{XSum} & \textbf{Writing} & \textbf{PubMed} & \textbf{SQuAD} & \textbf{Avg.} \\
    \midrule[0.1pt]

RoBERTa-base
& 0.4367 & 0.3997 & 0.2040 & 0.3242 & 0.3412
& 0.4685 & 0.3608 & 0.2704 & 0.3318 & 0.3579 \\

RoBERTa-large
& 0.4114 & 0.4658 & 0.1849 & 0.2589 & 0.3303
& 0.3630 & 0.3049 & 0.2334 & 0.1995 & 0.2752 \\

Likelihood
& 0.0924 & 0.3382 & 0.2429 & 0.1410 & 0.2036
& 0.2498 & 0.4413 & 0.3236 & 0.2647 & 0.3198 \\

Entropy
& 0.8338 & 0.6656 & 0.6371 & 0.7929 & 0.7323
& 0.6395 & 0.5096 & 0.5576 & 0.6588 & 0.5914 \\

LogRank
& 0.0764 & 0.2712 & 0.2199 & 0.1094 & 0.1692
& 0.2227 & 0.3917 & 0.3165 & 0.2271 & 0.2895 \\

LRR
& 0.0632 & 0.1432 & 0.1844 & 0.0677 & 0.1146
& 0.1853 & 0.2626 & 0.3282 & 0.1566 & 0.2332 \\

DNA-GPT$\diamondsuit$
& 0.1424 & 0.3877 & 0.0568 & 0.2228 & 0.2024
& 0.3356 & 0.4743 & 0.1902 & 0.3788 & 0.3447 \\

NPR$\diamondsuit$
& 0.2845 & 0.5624 & 0.2879 & 0.3312 & 0.3665
& 0.3364 & 0.6816 & 0.3287 & 0.3576 & 0.4261 \\

DetectGPT$\diamondsuit$
& 0.3517 & 0.6638 & 0.5201 & 0.4381 & 0.4934
& 0.3846 & 0.7510 & 0.4440 & 0.4846 & 0.5161 \\

Fast-DetectGPT
& 0.1960 & 0.4747 & 0.1831 & 0.2624 & 0.2790
& 0.2341 & 0.3853 & 0.2591 & 0.3012 & 0.2949 \\

ImBD
& 0.8868 & 0.8437 & 0.3092 & 0.7350 & 0.6937
& 0.7536 & 0.7205 & 0.4184 & 0.5867 & 0.6198 \\

\midrule[0.1pt]

\textbf{CSDF (Ours)}
& \textbf{0.9924} & \textbf{0.9599} & \textbf{0.9222} & \textbf{0.9680} & \textbf{0.9606}
& \textbf{0.9681} & \textbf{0.9446} & \textbf{0.8759} & \textbf{0.9384} & \textbf{0.9318} \\

    \bottomrule[1pt]
  \end{tabular}%
  }

  \vspace{5pt}

  \resizebox{\textwidth}{!}{%
  \begin{tabular}{@{}l|ccccc|ccccc@{}}
    \toprule[1pt]
    \multirow{2}{*}{\textbf{Method}}
    & \multicolumn{5}{c|}{\textbf{Qwen3.7-plus}}
    & \multicolumn{5}{c}{\textbf{Deepseek-v4}}\\
    & \textbf{XSum} & \textbf{Writing} & \textbf{PubMed} & \textbf{SQuAD} & \textbf{Avg.} & \textbf{XSum} & \textbf{Writing} & \textbf{PubMed} & \textbf{SQuAD} & \textbf{Avg.} \\
    \midrule[0.1pt]

RoBERTa-base
& 0.5112 & 0.3258 & 0.1188 & 0.3453 & 0.3253
& 0.4660 & 0.3994 & 0.1110 & 0.3316 & 0.3270 \\

RoBERTa-large
& 0.2933 & 0.2854 & 0.0976 & 0.1606 & 0.2092
& 0.4088 & 0.3857 & 0.1162 & 0.2525 & 0.2908 \\

Likelihood
& 0.2015 & 0.5298 & 0.3351 & 0.3055 & 0.3430
& 0.3897 & 0.7488 & 0.4508 & 0.4847 & 0.5185 \\

Entropy
& 0.8008 & 0.6422 & 0.6399 & 0.7442 & 0.7068
& 0.6694 & 0.4258 & 0.6555 & 0.6302 & 0.5952 \\

LogRank
& 0.1686 & 0.4487 & 0.3244 & 0.2656 & 0.3018
& 0.3535 & 0.7096 & 0.4478 & 0.4523 & 0.4908 \\

LRR
& 0.1236 & 0.2681 & 0.3220 & 0.2006 & 0.2286
& 0.2749 & 0.5659 & 0.4440 & 0.3655 & 0.4126 \\

DNA-GPT$\diamondsuit$
& 0.2794 & 0.6245 & 0.0465 & 0.4575 & 0.3520
& 0.4537 & 0.7510 & 0.0600 & 0.5723 & 0.4593 \\

NPR$\diamondsuit$
& 0.3030 & 0.6553 & 0.2337 & 0.4019 & 0.3985
& 0.5474 & 0.7672 & 0.3768 & 0.5568 & 0.5620 \\

DetectGPT$\diamondsuit$
& 0.4532 & 0.7122 & 0.4304 & 0.5786 & 0.5436
& 0.6766 & 0.7831 & 0.7165 & 0.6933 & 0.7174 \\

Fast-DetectGPT
& 0.5335 & 0.8912 & 0.4195 & 0.7443 & 0.6471
& 0.7075 & 0.9056 & 0.7952 & 0.7962 & 0.8011 \\

ImBD
& 0.9569 & 0.9376 & 0.5765 & 0.9039 & 0.8437
& 0.9068 & \textbf{0.9283} & 0.5223 & 0.8596 & 0.8042 \\

\midrule[0.1pt]

\textbf{CSDF (Ours)}
& \textbf{1.0000} & \textbf{0.9891} & \textbf{0.9746} & \textbf{0.9909} & \textbf{0.9886}
& \textbf{0.9720} & 0.9096 & \textbf{0.9330} & \textbf{0.9449} & \textbf{0.9398} \\

    \bottomrule[1pt]
  \end{tabular}%
  }
    \caption{
    Detection results on texts expanded by mainstream advanced models
    (Claude-sonnet-5, GPT-5.6, Gemini-3.5, Grok-4.5, Qwen3.7-plus, and Deepseek-v4).
    The best results are highlighted in \textbf{bold}.
  }
  \label{table13}
\end{table*}

\begin{table*}[t!]
  \centering
  \resizebox{\textwidth}{!}{%
  \begin{tabular}{@{}l|ccccc|ccccc@{}}
    \toprule[1pt]
    \multirow{2}{*}{\textbf{Method}}
    & \multicolumn{5}{c|}{\textbf{Claude-sonnet-5}}
    & \multicolumn{5}{c}{\textbf{GPT-5.6}}\\
    & \textbf{XSum} & \textbf{Writing} & \textbf{PubMed} & \textbf{SQuAD} & \textbf{Avg.} & \textbf{XSum} & \textbf{Writing} & \textbf{PubMed} & \textbf{SQuAD} & \textbf{Avg.} \\
    \midrule[0.1pt]

RoBERTa-base
& 0.4928 & 0.4244 & 0.2744 & 0.3355 & 0.3818
& 0.4797 & 0.4871 & 0.4318 & 0.4117 & 0.4526 \\

RoBERTa-large
& 0.4801 & 0.3857 & 0.2549 & 0.3321 & 0.3632
& 0.5257 & 0.5435 & 0.4345 & 0.4461 & 0.4874 \\

Likelihood
& 0.3515 & 0.6430 & 0.4142 & 0.4712 & 0.4700
& 0.6660 & 0.8096 & 0.5216 & 0.6179 & 0.6538 \\

Entropy
& 0.5609 & 0.2858 & 0.5371 & 0.4484 & 0.4580
& 0.2985 & 0.1499 & 0.4596 & 0.3644 & 0.3181 \\

LogRank
& 0.3339 & 0.6199 & 0.4128 & 0.4464 & 0.4533
& 0.6307 & 0.7813 & 0.5231 & 0.5892 & 0.6311 \\

LRR
& 0.3182 & 0.5394 & 0.4363 & 0.3904 & 0.4211
& 0.5037 & 0.6296 & 0.5093 & 0.4650 & 0.5269 \\

DNA-GPT$\diamondsuit$
& 0.3794 & 0.6259 & 0.2157 & 0.5223 & 0.4358
& 0.5711 & 0.6708 & 0.5178 & 0.5531 & 0.5782 \\

NPR$\diamondsuit$
& 0.4443 & 0.7061 & 0.4312 & 0.4696 & 0.5128
& 0.5570 & 0.7666 & 0.5469 & 0.5184 & 0.5972 \\

DetectGPT$\diamondsuit$
& 0.4816 & 0.7168 & \textbf{0.6401} & 0.5065 & 0.5862
& 0.5956 & 0.7810 & 0.5390 & 0.5637 & 0.6198 \\

Fast-DetectGPT
& 0.3046 & 0.4348 & 0.3661 & 0.3231 & 0.3572
& 0.4986 & 0.5868 & 0.4982 & 0.4728 & 0.5141 \\

ImBD
& 0.8156 & 0.7732 & 0.3117 & 0.6443 & 0.6362
& \textbf{0.8056} & \textbf{0.8445} & 0.5915 & \textbf{0.7340} & \textbf{0.7439} \\

\midrule[0.1pt]

\textbf{CSDF (Ours)}
& \textbf{0.8468} & \textbf{0.8243} & 0.6251 & \textbf{0.7915} & \textbf{0.7719}
& 0.7416 & 0.7887 & \textbf{0.6613} & 0.6942 & 0.7215 \\

    \bottomrule[1pt]
  \end{tabular}%
  }

  \vspace{5pt}

  \resizebox{\textwidth}{!}{%
  \begin{tabular}{@{}l|ccccc|ccccc@{}}
    \toprule[1pt]
    \multirow{2}{*}{\textbf{Method}}
    & \multicolumn{5}{c|}{\textbf{Gemini-3.5}}
    & \multicolumn{5}{c}{\textbf{Grok-4.5}}\\
    & \textbf{XSum} & \textbf{Writing} & \textbf{PubMed} & \textbf{SQuAD} & \textbf{Avg.} & \textbf{XSum} & \textbf{Writing} & \textbf{PubMed} & \textbf{SQuAD} & \textbf{Avg.} \\
    \midrule[0.1pt]

RoBERTa-base
& 0.3409 & 0.3530 & 0.2530 & 0.2952 & 0.3105
& 0.3278 & 0.3862 & 0.3936 & 0.3037 & 0.3528 \\

RoBERTa-large
& 0.4288 & 0.4233 & 0.2935 & 0.3341 & 0.3699
& 0.3661 & 0.4271 & 0.3847 & 0.2800 & 0.3645 \\

Likelihood
& 0.1958 & 0.4994 & 0.4804 & 0.3207 & 0.3741
& 0.3269 & 0.3731 & 0.3727 & 0.3469 & 0.3549 \\

Entropy
& 0.6569 & 0.3923 & 0.4085 & 0.5411 & 0.4997
& 0.4675 & 0.4354 & 0.5155 & 0.4936 & 0.4780 \\

LogRank
& 0.1760 & 0.4633 & 0.4679 & 0.2920 & 0.3498
& 0.2928 & 0.3373 & 0.3714 & 0.3045 & 0.3265 \\

LRR
& 0.1561 & 0.3649 & 0.4350 & 0.2399 & 0.2990
& 0.2236 & 0.2547 & 0.3843 & 0.2110 & 0.2684 \\

DNA-GPT$\diamondsuit$
& 0.2222 & 0.4983 & 0.2132 & 0.3654 & 0.3248
& 0.3566 & 0.3928 & 0.4641 & 0.3790 & 0.3981 \\

NPR$\diamondsuit$
& 0.2370 & 0.5601 & 0.3354 & 0.3111 & 0.3609
& 0.2673 & 0.4377 & 0.4278 & 0.3436 & 0.3691 \\

DetectGPT$\diamondsuit$
& 0.2529 & 0.5824 & 0.4922 & 0.3527 & 0.4201
& 0.3023 & 0.4573 & 0.4296 & 0.3771 & 0.3916 \\

Fast-DetectGPT
& 0.1480 & 0.3548 & 0.2369 & 0.1877 & 0.2319
& 0.1536 & 0.1816 & 0.2796 & 0.1668 & 0.1954 \\

ImBD
& 0.7275 & 0.7147 & 0.3892 & 0.6412 & 0.6181
& 0.5900 & 0.5159 & 0.4688 & 0.5151 & 0.5224 \\

\midrule[0.1pt]

\textbf{CSDF (Ours)}
& \textbf{0.9765} & \textbf{0.9270} & \textbf{0.8695} & \textbf{0.9066} & \textbf{0.9199}
& \textbf{0.7390} & \textbf{0.7880} & \textbf{0.6450} & \textbf{0.6956} & \textbf{0.7169} \\

    \bottomrule[1pt]
  \end{tabular}%
  }

  \vspace{5pt}

  \resizebox{\textwidth}{!}{%
  \begin{tabular}{@{}l|ccccc|ccccc@{}}
    \toprule[1pt]
    \multirow{2}{*}{\textbf{Method}}
    & \multicolumn{5}{c|}{\textbf{Qwen3.7-plus}}
    & \multicolumn{5}{c}{\textbf{Deepseek-v4}}\\
    & \textbf{XSum} & \textbf{Writing} & \textbf{PubMed} & \textbf{SQuAD} & \textbf{Avg.} & \textbf{XSum} & \textbf{Writing} & \textbf{PubMed} & \textbf{SQuAD} & \textbf{Avg.} \\
    \midrule[0.1pt]

RoBERTa-base
& 0.3507 & 0.3626 & 0.3984 & 0.2901 & 0.3504
& 0.5553 & 0.5556 & 0.4850 & 0.5524 & 0.5371 \\

RoBERTa-large
& 0.3980 & 0.4258 & 0.3855 & 0.3373 & 0.3866
& 0.5863 & 0.5585 & 0.5157 & 0.5370 & 0.5494 \\

Likelihood
& 0.2290 & 0.4786 & 0.3669 & 0.3440 & 0.3546
& 0.5479 & 0.7372 & 0.5544 & 0.6258 & 0.6163 \\

Entropy
& 0.6156 & 0.4256 & 0.5470 & 0.5467 & 0.5337
& 0.4572 & 0.2632 & 0.4679 & 0.4083 & 0.3992 \\

LogRank
& 0.2076 & 0.4391 & 0.3673 & 0.3166 & 0.3327
& 0.5350 & 0.7177 & 0.5504 & 0.6100 & 0.6033 \\

LRR
& 0.1854 & 0.3394 & 0.3984 & 0.2668 & 0.2975
& 0.4867 & 0.6266 & 0.5323 & 0.5341 & 0.5449 \\

DNA-GPT$\diamondsuit$
& 0.1929 & 0.4636 & 0.4248 & 0.3191 & 0.3501
& 0.5348 & 0.6273 & 0.5482 & 0.5964 & 0.5767 \\

NPR$\diamondsuit$
& 0.2281 & 0.4597 & 0.4007 & 0.2935 & 0.3455
& 0.4708 & 0.7277 & 0.5170 & 0.5826 & 0.5745 \\

DetectGPT$\diamondsuit$
& 0.2409 & 0.4980 & 0.3991 & 0.3288 & 0.3667
& 0.4958 & 0.7473 & 0.5192 & 0.6082 & 0.5926 \\

Fast-DetectGPT
& 0.1797 & 0.3903 & 0.3269 & 0.2593 & 0.2891
& 0.5238 & 0.6293 & 0.5583 & 0.6008 & 0.5780 \\

ImBD
& 0.8379 & 0.7676 & 0.5600 & 0.7310 & 0.7241
& 0.7544 & \textbf{0.7850} & 0.6237 & \textbf{0.7205} & 0.7209 \\

\midrule[0.1pt]

\textbf{CSDF (Ours)}
& \textbf{0.9827} & \textbf{0.9511} & \textbf{0.7920} & \textbf{0.9455} & \textbf{0.9178}
& \textbf{0.7897} & 0.7556 & \textbf{0.6416} & 0.7026 & \textbf{0.7224} \\

    \bottomrule[1pt]
  \end{tabular}%
  }
    \caption{
    Detection results on texts rewritten by mainstream advanced models
    (Claude-sonnet-5, GPT-5.6, Gemini-3.5, Grok-4.5, Qwen3.7-plus, and Deepseek-v4).
    The best results are highlighted in \textbf{bold}.
  }
  \label{table14}
\end{table*}

\vspace{0.1cm}
\noindent \textbf{Detailed results of machine-expanded text detection under advanced models.} Table~\ref{table13} reports the AUROC results for detecting texts expanded by six advanced models across four domains. Expansion represents a challenging and realistic form of human--AI collaboration: unlike fully generated text, an expanded passage typically preserves the semantic core and substantial human-authored context of the source while incorporating machine-generated details and discourse structures. Consequently, machine-originated signals may be localized and interleaved with human-written content, weakening document-level statistical cues and reducing the reliability of detectors that depend primarily on homogeneous generation artifacts. Despite this challenge, CSDF achieves the best performance in 22 of the 24 model--domain combinations and leads on all six generator averages. Averaged across the six source models, CSDF obtains an AUROC of 0.9401, outperforming the strongest overall baseline, ImBD at 0.7557, by 18.44 percentage points. This advantage remains consistent across generators, with model-level gains ranging from 7.72 points on GPT-5.6 to 31.20 points on Grok-4.5; even its lowest model-wise average reaches 0.8785. The improvement is particularly pronounced on PubMed, where specialized terminology and biomedical discourse introduce a substantial domain shift. On this dataset, CSDF surpasses ImBD by 22.28--61.30 percentage points across the six generators, corresponding to an average gain of 43.01 points. The concentration of gains in this challenging domain suggests that CSDF captures more transferable evidence than methods dominated by surface-level statistics. Specifically, the hierarchical content branch models semantic consistency and localized changes at multiple contextual granularities, while the style branch captures token-level generation preferences that may persist within newly introduced spans. These complementary signals enable CSDF to detect partial machine intervention reliably, even when human- and machine-originated characteristics coexist within the same passage.

\vspace{0.1cm}
\noindent \textbf{Detailed results of machine-rewritten text detection under advanced models.} As shown in Table~\ref{table14}, rewriting is markedly more challenging than expansion because it preserves the source semantics while replacing much of its lexical and syntactic realization. Averaged over the six source models, CSDF obtains an AUROC of 0.7951, exceeding ImBD at 0.6609 by 13.42 percentage points. The improvements are largest for Gemini-3.5 (+30.18 points), Grok-4.5 (+19.45 points), Qwen3.7-plus (+19.37 points), and Claude-sonnet-5 (+13.57 points), demonstrating that the complementary content and style views remain effective when surface-level cues are extensively altered. The results also expose the limits of this advantage: CSDF trails ImBD by 2.24 points on GPT-5.6 on average and yields a modest 0.15-point gain on DeepSeek-v4, while slightly trailing DetectGPT on Claude-sonnet-5 PubMed. These exceptions suggest that rewriting can suppress or reshape detectable preferences in a model- and domain-dependent manner. Nevertheless, CSDF achieves the best average result on five of the six source models and substantially improves the overall mean, showing more reliable cross-model transfer than single-space statistical detectors without obscuring the remaining difficult cases.

\begin{table*}[t!]
\centering
\begin{tabular}{l|cccc|cccc}
\toprule[1.0pt]
\multirow{2}{*}{\textbf{Method}} & \multicolumn{3}{c}{\textbf{GPT-3.5}} & \multirow{2}{*}{\textbf{Avg.}} & \multicolumn{3}{c}{\textbf{GPT-4o}} & \multirow{2}{*}{\textbf{Avg.}} \\
& \textbf{XSum} & \textbf{Writing} & \textbf{PubMed} &  & \textbf{XSum} & \textbf{Writing} & \textbf{PubMed} &  \\
\midrule[0.1pt]
RoBERTa-base & 0.4269 & 0.4526 & 0.4817 & 0.4537 & 0.4649 & 0.5335 & 0.4524 & 0.4836 \\
RoBERTa-large & 0.5548 & 0.5476 & 0.4676 & 0.5233 & 0.5325 & 0.5107 & 0.4824 & 0.5085 \\
Likelihood & 0.2774 & 0.5448 & 0.4480 & 0.4234 & 0.4290 & 0.6834 & 0.4955 & 0.5360 \\
Entropy & 0.6236 & 0.4563 & 0.5160 & 0.5320 & 0.5351 & 0.3281 & 0.4923 & 0.4518 \\
LogRank & 0.2528 & 0.4847 & 0.4454 & 0.3943 & 0.4064 & 0.6581 & 0.4936 & 0.5194 \\
LRR & 0.2185 & 0.3208 & 0.4505 & 0.3299 & 0.3647 & 0.5528 & 0.4820 & 0.4665 \\
DNA-GPT & 0.2720 & 0.5170 & 0.4020 & 0.3970 & 0.4258 & 0.6006 & 0.4688 & 0.4984 \\
NPR & 0.2873 & 0.5753 & 0.4248 & 0.4291 & 0.4066 & 0.7067 & 0.4811 & 0.5315 \\
DetectGPT & 0.3118 & 0.6023 & 0.4320 & 0.4487 & 0.4350 & 0.7270 & 0.4949 & 0.5523 \\
Fast-DetectGPT & 0.2683 & 0.5518 & 0.4407 & 0.4203 & 0.3961 & 0.6212 & 0.4847 & 0.5007 \\
ImBD & 0.8641 & 0.8820 & 0.6070 & 0.7844 & 0.7962 & 0.8174 & 0.6105 & 0.7414 \\
\midrule[0.1pt]
\textbf{CSDF (Ours)} & \textbf{0.9768} & \textbf{0.9607} & \textbf{0.7367} & \textbf{0.8914} & \textbf{0.8864} & \textbf{0.8292} & \textbf{0.6909} & \textbf{0.8022} \\
\bottomrule[1.0pt]
\end{tabular}
\caption{Performance on detecting GPT-3.5 and GPT-4o rewritten text.}
\label{table8}
\end{table*}


\begin{table*}[t!]
\centering
\setlength{\tabcolsep}{3.5pt}
\resizebox{\textwidth}{!}{%
\begin{tabular}{@{}l|l|ccccc|ccccc@{}}
\toprule[1.0pt]
\multirow{2}{*}{\textbf{Dataset}} & \multirow{2}{*}{\textbf{Method}}
& \multicolumn{5}{c|}{\textbf{Polished}}
& \multicolumn{5}{c}{\textbf{Rewritten}} \\
& & Qwen2 & Llama-3 & Mistral & Deepseek & Avg. & Qwen2 & Llama-3 & Mistral & Deepseek & Avg. \\
\midrule[0.1pt]
\multirow{10}{*}{XSum}
& Likelihood & 0.2520 & 0.5695 & 0.4353 & 0.5438 & 0.4502 & 0.2741 & 0.5851 & 0.3612 & 0.5170 & 0.4344 \\
& Entropy & 0.7623 & 0.6348 & 0.6539 & 0.6402 & 0.6728 & 0.6396 & 0.5165 & 0.6038 & 0.5862 & 0.5865 \\
& LogRank & 0.2246 & 0.5412 & 0.3980 & 0.5288 & 0.4232 & 0.2564 & 0.5589 & 0.3399 & 0.5053 & 0.4151 \\
& LRR & 0.1875 & 0.4530 & 0.3112 & 0.4859 & 0.3594 & 0.2376 & 0.4905 & 0.3071 & 0.4742 & 0.3774 \\
& DNA-GPT & 0.3352 & 0.5599 & 0.4555 & 0.5586 & 0.4773 & 0.3255 & 0.5411 & 0.4006 & 0.4928 & 0.4400 \\
& NPR & 0.3896 & 0.6144 & 0.4594 & 0.5476 & 0.5028 & 0.2443 & 0.4986 & 0.2888 & 0.4380 & 0.3674 \\
& DetectGPT & 0.4885 & 0.6904 & 0.5480 & 0.6172 & 0.5860 & 0.2726 & 0.5436 & 0.3115 & 0.4512 & 0.3947 \\
& Fast-DetectGPT & 0.5945 & 0.8192 & 0.7034 & 0.8177 & 0.7337 & 0.2853 & 0.6911 & 0.3938 & 0.6647 & 0.5087 \\
& ImBD & 0.9580 & 0.9897 & 0.9634 & 0.9740 & 0.9713 & 0.8940 & 0.9708 & 0.8294 & \textbf{0.8732} & 0.8919 \\
& \textbf{CSDF (Ours)} & \textbf{0.9975} & \textbf{0.9924} & \textbf{0.9927} & \textbf{0.9943} & \textbf{0.9942} & \textbf{0.9916} & \textbf{0.9923} & \textbf{0.9776} & 0.8587 & \textbf{0.9550} \\
\midrule[0.1pt]
\multirow{10}{*}{SQuAD}
& Likelihood & 0.3635 & 0.6388 & 0.5633 & 0.6408 & 0.5516 & 0.3657 & 0.6584 & 0.5017 & 0.6540 & 0.5450 \\
& Entropy & 0.6931 & 0.5920 & 0.5993 & 0.5426 & 0.6068 & 0.5718 & 0.4639 & 0.5128 & 0.4514 & 0.5000 \\
& LogRank & 0.3395 & 0.6410 & 0.5368 & 0.6167 & 0.5335 & 0.3401 & 0.6380 & 0.4843 & 0.6432 & 0.5264 \\
& LRR & 0.2996 & 0.5150 & 0.4524 & 0.5291 & 0.4490 & 0.2925 & 0.5385 & 0.4256 & 0.5858 & 0.4606 \\
& DNA-GPT & 0.4916 & 0.6584 & 0.6172 & 0.6782 & 0.6114 & 0.4577 & 0.6116 & 0.5413 & 0.6085 & 0.5558 \\
& NPR & 0.4399 & 0.6511 & 0.5479 & 0.5449 & 0.5460 & 0.3238 & 0.5539 & 0.4346 & 0.5490 & 0.4653 \\
& DetectGPT & 0.5396 & 0.7229 & 0.6410 & 0.6320 & 0.6339 & 0.3550 & 0.6051 & 0.4609 & 0.5763 & 0.4993 \\
& Fast-DetectGPT & 0.7056 & 0.8855 & 0.8317 & 0.8344 & 0.8143 & 0.3764 & 0.7425 & 0.5272 & 0.7313 & 0.5944 \\
& ImBD & 0.8836 & 0.9491 & 0.9099 & 0.9166 & 0.9148 & 0.7860 & 0.9076 & 0.7612 & \textbf{0.7708} & 0.8064 \\
& \textbf{CSDF (Ours)} & \textbf{0.9839} & \textbf{0.9758} & \textbf{0.9732} & \textbf{0.9346} & \textbf{0.9669} & \textbf{0.9602} & \textbf{0.9691} & \textbf{0.8975} & 0.7316 & \textbf{0.8896} \\
\midrule[0.1pt]
\multirow{10}{*}{Writing}
& Likelihood & 0.6208 & 0.8500 & 0.7657 & 0.8816 & 0.7795 & 0.4354 & 0.8435 & 0.5133 & 0.7708 & 0.6408 \\
& Entropy & 0.5903 & 0.4371 & 0.4692 & 0.2941 & 0.4476 & 0.6013 & 0.3442 & 0.5440 & 0.3579 & 0.4619 \\
& LogRank & 0.5694 & 0.8192 & 0.7147 & 0.8675 & 0.7427 & 0.3810 & 0.8068 & 0.4640 & 0.7466 & 0.5996 \\
& LRR & 0.4203 & 0.6876 & 0.5261 & 0.7880 & 0.6055 & 0.2457 & 0.6418 & 0.3282 & 0.6494 & 0.4663 \\
& DNA-GPT & 0.6795 & 0.8244 & 0.7545 & 0.8725 & 0.7834 & 0.5860 & 0.7808 & 0.5801 & 0.7260 & 0.6682 \\
& NPR & 0.7870 & 0.8904 & 0.7889 & 0.8987 & 0.8413 & 0.5864 & 0.8101 & 0.5309 & 0.7240 & 0.6629 \\
& DetectGPT & 0.8298 & 0.8984 & 0.8589 & 0.8987 & 0.8715 & 0.6323 & 0.8380 & 0.5877 & 0.7518 & 0.7025 \\
& Fast-DetectGPT & 0.8967 & 0.9562 & 0.9141 & 0.9539 & 0.9302 & 0.6089 & 0.9338 & 0.6480 & 0.8408 & 0.7579 \\
& ImBD & 0.9597 & 0.9888 & 0.9631 & \textbf{0.9794} & 0.9728 & 0.8794 & 0.9743 & 0.8324 & \textbf{0.9024} & 0.8971 \\
& \textbf{CSDF (Ours)} & \textbf{0.9993} & \textbf{0.9958} & \textbf{0.9940} & 0.9789 & \textbf{0.9920} & \textbf{0.9962} & \textbf{0.9908} & \textbf{0.9485} & 0.8667 & \textbf{0.9505} \\
\bottomrule[1.0pt]
\end{tabular}%
}
\caption{Performance on open-source model polished and rewritten text. Left: polished; right: rewritten.}
\label{table9}
\end{table*}

\vspace{0.1cm}
\noindent \textbf{Detailed results of machine-rewritten text detection under closed-source model.} Table~\ref{table8} reports AUROC results for detecting text rewritten by GPT-3.5 and GPT-4o across XSum, Writing, and PubMed.
Rewriting constitutes one of the most challenging modification types, as it involves substantial lexical and syntactic restructuring while preserving the original semantics, thereby suppressing the surface cues that simpler detectors rely on.
Accordingly, several baselines exhibit near-chance or below-chance performance under cross-domain evaluation: Likelihood and LogRank drop below 0.30 on XSum for GPT-3.5 (0.2774 and 0.2528, respectively), and LRR falls as low as 0.2185, confirming their dependence on shallow distributional features that rewriting effectively neutralizes.
Even perturbation-based methods such as DetectGPT and Fast-DetectGPT fail to exceed 0.32 on XSum for GPT-3.5, indicating that the curvature-based detection premise is severely weakened when the original text undergoes thorough restructuring.
CSDF achieves the best performance across all datasets for both sources, reaching an average AUROC of 0.8914 for GPT-3.5 and 0.8022 for GPT-4o, yielding consistent gains of 10.70 and 6.08 percentage points over ImBD.
The improvements are particularly pronounced on PubMed, where specialized vocabulary and discourse conventions amplify the distributional shift between training and test domains: CSDF improves over ImBD by 12.97 percentage points (0.7367 vs.\ 0.6070) under GPT-3.5 and 8.04 percentage points (0.6909 vs.\ 0.6105) under GPT-4o, indicating that the dual-view design provides stronger transferability in domain-specialized settings.
Although the stronger GPT-4o reduces performance across all methods---reflecting its superior ability to produce human-like rewrites---CSDF maintains a clear margin, demonstrating that jointly modeling content features from the representation space and style patterns from the distribution space provides more robust detection cues even when surface-level artifacts are substantially diminished.

\noindent \textbf{Detailed results of machine-polished and machine-rewritten text detection under open-source models.} Table~\ref{table9} presents a comparative analysis of various methods for detecting text polished and rewritten by open-source models, including Qwen2, Llama-3, Mistral, and DeepSeek. Overall, CSDF exhibits the strongest and most stable cross-model and cross-domain generalization among all evaluated methods. For machine-polished text, CSDF achieves near-ceiling performance, attaining average AUROCs of 0.9942 on XSum, 0.9669 on SQuAD, and 0.9920 on Writing, which correspond to gains of 2.29, 5.21, and 1.92 percentage points over ImBD, respectively. The only exception occurs on Writing for DeepSeek, where CSDF is virtually on par with ImBD, trailing by just 0.05 percentage points. Notably, the largest improvement appears on SQuAD, which consists of factual question-answering passages with domain-specific discourse structures that differ substantially from the training distribution, underscoring the advantage of multi-granularity content modeling in bridging domain gaps. For the more challenging machine-rewritten text, all methods experience a consistent drop in AUROC; nonetheless, CSDF maintains a clear lead, achieving average AUROCs of 0.9550 on XSum, 0.8896 on SQuAD, and 0.9505 on Writing, outperforming ImBD by 6.31, 8.32, and 5.34 percentage points, respectively. The widening performance advantage across all three rewritten domains further validates CSDF's dual-view design: while polishing introduces primarily surface-level modifications that competitive statistical detectors can partially capture, rewriting involves deeper structural transformations that attenuate shallow stylistic cues. Under such conditions, the complementary integration of content features from the representation space and style patterns from the distribution space becomes increasingly beneficial, enabling CSDF to capture both semantic-level shifts and generation-level preferences that persist even after thorough text restructuring.

\noindent \textbf{Detailed results on different machine-revised tasks.} Table \ref{table11} presents comprehensive performance results for four distinct machine-revised tasks (Rewrite, Polish, Expand, and Generate) on the XSum dataset. It encompasses multiple detectors evaluated on MRT generated by state-of-the-art source models, including ChatGPT, GPT-4o, Qwen2-7B, Llama-3-8B, Mistral-7B, and Deepseek-7B. The results reveal a distinct and well-defined task-dependent difficulty hierarchy. The Generate task approaches performance saturation for most competitive baselines, as fully MRT inherently introduces pervasive distributional artifacts that are relatively straightforward to detect. The Expand and Polish tasks occupy an intermediate difficulty tier, given that they retain segments of the original HWT while injecting machine-generated content or applying surface-level modifications. Conversely, the Rewrite task poses the most formidable challenge. In this scenario, the original semantic core is largely preserved while the surface linguistic form is comprehensively reconstructed, effectively neutralizing many conventional statistical cues relied upon by existing detectors.

Despite these challenges, CSDF achieves the best average AUROC on five of the six evaluated source models, reaching 0.9886 for ChatGPT, 0.9675 for GPT-4o, 0.9972 for Qwen2-7B, 0.9829 for Llama-3-8B, 0.9923 for Mistral-7B, and 0.9568 for DeepSeek-7B. Compared to the strongest baseline, ImBD, CSDF demonstrates consistent performance gains in most settings. Crucially, these margins are substantially amplified under the most challenging detection settings---exemplified by absolute improvements of 4.64 percentage points on GPT-4o and 4.59 percentage points on Mistral-7B---while naturally narrowing as task performance approaches the ceiling. Notably, CSDF's improvements are profoundly pronounced on the highly challenging Rewrite task, where it outperforms ImBD by large margins across five of the six source models. This phenomenon corroborates the fundamental design rationale of CSDF: the content branch captures residual semantic discrepancies through multi-granularity representation modeling, while the style branch identifies persistent, model-specific generation preferences embedded deep within the distribution space. The integration of these complementary perspectives enables CSDF to extract robust discriminative signals even when individual feature spaces are compromised, thereby validating the efficacy of the dual-view paradigm under the most demanding cross-model and cross-task conditions.

\begin{table*}[t!]
  \centering
  \resizebox{\textwidth}{!}{%
  \begin{tabular}{@{}l|ccccc|ccccc@{}}
    \toprule[1pt]
    \multirow{2}{*}{\textbf{Method}}
    & \multicolumn{5}{c|}{\textbf{ChatGPT}}
    & \multicolumn{5}{c}{\textbf{GPT-4o}}\\
    & \textbf{Rewrite} & \textbf{Polish} & \textbf{Expand} & \textbf{Generate} & \textbf{Avg.}
    & \textbf{Rewrite} & \textbf{Polish} & \textbf{Expand} & \textbf{Generate} & \textbf{Avg.} \\
    \midrule[0.1pt]
Likelihood
& 0.2774 & 0.4982 & 0.6105 & 0.9577 & 0.5860
& 0.4290 & 0.4396 & 0.5333 & 0.7585 & 0.5401 \\
Entropy
& 0.6236 & 0.6742 & 0.5390 & 0.3305 & 0.5418
& 0.5351 & 0.6122 & 0.4867 & 0.4792 & 0.5283 \\
LogRank
& 0.2528 & 0.4711 & 0.5849 & 0.9583 & 0.5668
& 0.4064 & 0.4002 & 0.5060 & 0.7486 & 0.5153 \\
LRR
& 0.2185 & 0.4016 & 0.5039 & 0.9164 & 0.5101
& 0.3647 & 0.3095 & 0.4304 & 0.6758 & 0.4451 \\
DNA-GPT
& 0.2720 & 0.5338 & 0.5706 & 0.9358 & 0.5773
& 0.4258 & 0.4974 & 0.5313 & 0.7528 & 0.5518 \\
NPR
& 0.2873 & 0.5659 & 0.5556 & 0.8827 & 0.5744
& 0.4066 & 0.5065 & 0.5242 & 0.7304 & 0.5419 \\
DetectGPT
& 0.3118 & 0.6343 & 0.6564 & 0.8796 & 0.6201
& 0.4350 & 0.6217 & 0.6318 & 0.7928 & 0.6203 \\
Fast-DetectGPT
& 0.2683 & 0.7312 & 0.7801 & 0.9906 & 0.6926
& 0.3961 & 0.6293 & 0.6357 & 0.8896 & 0.6377 \\
ImBD
& 0.8641 & 0.9853 & 0.9893 & \textbf{1.0000} & 0.9597
& 0.7962 & 0.9500 & 0.9396 & \textbf{0.9985} & 0.9211 \\
\midrule[0.1pt]
\textbf{CSDF (Ours)}
& \textbf{0.9768} & \textbf{0.9928} & \textbf{0.9953} & 0.9895 & \textbf{0.9886}
& \textbf{0.8864} & \textbf{0.9916} & \textbf{0.9943} & 0.9978 & \textbf{0.9675} \\
    \bottomrule[1pt]
  \end{tabular}%
  }

  \vspace{5pt}

  \resizebox{\textwidth}{!}{%
  \begin{tabular}{@{}l|ccccc|ccccc@{}}
    \toprule[1pt]
    \multirow{2}{*}{\textbf{Method}}
    & \multicolumn{5}{c|}{\textbf{Qwen2-7B}}
    & \multicolumn{5}{c}{\textbf{Llama-3-8B}}\\
    & \textbf{Rewrite} & \textbf{Polish} & \textbf{Expand} & \textbf{Generate} & \textbf{Avg.}
    & \textbf{Rewrite} & \textbf{Polish} & \textbf{Expand} & \textbf{Generate} & \textbf{Avg.} \\
    \midrule[0.1pt]
Likelihood
& 0.2741 & 0.2520 & 0.3404 & 0.7674 & 0.4085
& 0.5851 & 0.5695 & 0.6511 & 0.9468 & 0.6881 \\
Entropy
& 0.6396 & 0.7623 & 0.6823 & 0.5300 & 0.6536
& 0.5165 & 0.6348 & 0.6030 & 0.4493 & 0.5509 \\
LogRank
& 0.2564 & 0.2246 & 0.3179 & 0.7703 & 0.3923
& 0.5589 & 0.5412 & 0.6447 & 0.9499 & 0.6739 \\
LRR
& 0.2376 & 0.1875 & 0.2396 & 0.7408 & 0.3514
& 0.4905 & 0.4530 & 0.5942 & 0.9295 & 0.6168 \\
DNA-GPT
& 0.3255 & 0.3352 & 0.3558 & 0.7732 & 0.4474
& 0.5441 & 0.5599 & 0.6507 & 0.9808 & 0.6839 \\
NPR
& 0.2443 & 0.3896 & 0.3708 & 0.7796 & 0.4461
& 0.4986 & 0.6144 & 0.6720 & 0.9000 & 0.6713 \\
DetectGPT
& 0.2726 & 0.4885 & 0.4715 & 0.8995 & 0.5330
& 0.6536 & 0.6904 & 0.7632 & 0.8891 & 0.7491 \\
Fast-DetectGPT
& 0.2853 & 0.5945 & 0.6000 & 0.9625 & 0.6106
& 0.6911 & 0.8192 & 0.9330 & 0.9828 & 0.8565 \\
ImBD
& 0.8940 & 0.9580 & 0.9723 & \textbf{1.0000} & 0.9561
& 0.9708 & 0.9897 & 0.9780 & \textbf{0.9992} & \textbf{0.9844} \\
\midrule[0.1pt]
\textbf{CSDF (Ours)}
& \textbf{0.9916} & \textbf{0.9975} & \textbf{0.9997} & \textbf{1.0000} & \textbf{0.9972}
& \textbf{0.9923} & \textbf{0.9924} & \textbf{0.9790} & 0.9678 & 0.9829 \\
    \bottomrule[1pt]
  \end{tabular}%
  }

  \vspace{5pt}

  \resizebox{\textwidth}{!}{%
  \begin{tabular}{@{}l|ccccc|ccccc@{}}
    \toprule[1pt]
    \multirow{2}{*}{\textbf{Method}}
    & \multicolumn{5}{c|}{\textbf{Mistral-7B}}
    & \multicolumn{5}{c}{\textbf{Deepseek-7B}}\\
    & \textbf{Rewrite} & \textbf{Polish} & \textbf{Expand} & \textbf{Generate} & \textbf{Avg.}
    & \textbf{Rewrite} & \textbf{Polish} & \textbf{Expand} & \textbf{Generate} & \textbf{Avg.} \\
    \midrule[0.1pt]
Likelihood
& 0.3613 & 0.4353 & 0.7056 & 0.9443 & 0.6116
& 0.5170 & 0.5438 & 0.7802 & 0.9886 & 0.7079 \\
Entropy
& 0.6028 & 0.6539 & 0.4864 & 0.4059 & 0.5373
& 0.5862 & 0.6402 & 0.4609 & 0.2822 & 0.4924 \\
LogRank
& 0.3399 & 0.3980 & 0.6828 & 0.9406 & 0.5903
& 0.5053 & 0.5288 & 0.7818 & 0.9875 & 0.7009 \\
LRR
& 0.3071 & 0.3112 & 0.5985 & 0.8924 & 0.5273
& 0.4742 & 0.4859 & 0.7431 & 0.9696 & 0.6682 \\
DNA-GPT
& 0.4006 & 0.4555 & 0.6705 & 0.9353 & 0.6151
& 0.4928 & 0.5586 & 0.7295 & 0.9837 & 0.6912 \\
NPR
& 0.2888 & 0.4594 & 0.5885 & 0.9096 & 0.5616
& 0.4380 & 0.5476 & 0.6628 & 0.9465 & 0.6487 \\
DetectGPT
& 0.3115 & 0.5480 & 0.6964 & 0.9573 & 0.6283
& 0.4512 & 0.6172 & 0.7499 & 0.9744 & 0.6982 \\
Fast-DetectGPT
& 0.3938 & 0.7034 & 0.9161 & 0.9984 & 0.7529
& 0.6647 & 0.8177 & 0.9286 & 0.9996 & 0.8527 \\
ImBD
& 0.8294 & 0.9634 & 0.9929 & \textbf{1.0000} & 0.9464
& \textbf{0.8732} & 0.9740 & 0.9766 & \textbf{1.0000} & 0.9560 \\
\midrule[0.1pt]
\textbf{CSDF (Ours)}
& \textbf{0.9776} & \textbf{0.9927} & \textbf{0.9996} & 0.9992 & \textbf{0.9923}
& 0.8587 & \textbf{0.9943} & \textbf{0.9810} & 0.9932 & \textbf{0.9568} \\
    \bottomrule[1pt]
  \end{tabular}%
  }
\caption{Detailed results across diverse AI-modified tasks on XSum.}
\label{table11}
\end{table*}

\end{document}